\documentclass[10pt,a4paper]{article}
\usepackage[margin=2.1cm]{geometry}
\usepackage[T1]{fontenc}
\usepackage{times}
\usepackage[utf8]{inputenc}
\usepackage[english]{babel}
\usepackage{amsmath,amssymb}
\usepackage{graphicx}
\usepackage{booktabs,multirow,array,makecell}
\usepackage[table]{xcolor}
\usepackage{algorithm,algpseudocode}
\usepackage{enumitem,microtype,adjustbox,etoolbox,placeins,tcolorbox,flafter,pifont}
\usepackage{cite}
\usepackage[colorlinks=true,linkcolor=blue!60!black,citecolor=blue!60!black,urlcolor=blue!60!black,hyperfootnotes=false]{hyperref}

\DeclareUnicodeCharacter{2460}{\ding{172}}
\DeclareUnicodeCharacter{2461}{\ding{173}}
\DeclareUnicodeCharacter{2462}{\ding{174}}
\DeclareUnicodeCharacter{2014}{---}
\DeclareUnicodeCharacter{2192}{\ensuremath{\rightarrow}}

\newenvironment{promptbox}[2][]{\par\addvspace{6pt}\noindent\rule{\linewidth}{0.4pt}\par\nobreak\noindent\textbf{#2}\par\nobreak\smallskip\begingroup}{\par\endgroup\nobreak\smallskip\noindent\rule{\linewidth}{0.4pt}\par\addvspace{6pt}}
\newcommand{\FitWidth}[1]{\adjustbox{max width=\linewidth}{#1}}
\title{\textbf{Dual-Stream Agentic Memory Construction and Evaluation for Long-Term Persona-Driven Conversational Systems}}
\author{%
Rongsheng Zhang$^{1,2\dagger}$,
Ruofan Hu$^{1,2\dagger}$,
Weijie Chen$^{2}$,
Jiji Tang$^{2}$,
Shengyang Xu$^{1}$,\\
Junnan Ren$^{2}$,
Tangjie Lv$^{2}$,
Tao Jin$^{1}$,
Zhou Zhao$^{1*}$\\[4pt]
\small $^{1}$Zhejiang University, Hangzhou 310027, China\\
\small $^{2}$Fuxi AI Lab, NetEase Inc., Hangzhou 310052, China\\
\small $^{\dagger}$These authors contributed equally to this work. \quad $^{*}$Corresponding author: \texttt{zhaozhou@zju.edu.cn}
}
\date{}

\ExplSyntaxOn
\ior_new:N \g_arxiv_bbl_ior
\int_new:N \l_arxiv_bibitem_int
\seq_new:N \l_arxiv_bibitem_seq
\cs_new_protected:Npn \arxiv_seed_citations:
  {
    \ior_open:NnT \g_arxiv_bbl_ior { \jobname.bbl }
      {
        \int_zero:N \l_arxiv_bibitem_int
        \ior_str_map_inline:Nn \g_arxiv_bbl_ior
          {
            \regex_extract_once:nnNT { \A \s* \\bibitem \{ ([^{}]+) \} }
              { ##1 } \l_arxiv_bibitem_seq
              {
                \int_incr:N \l_arxiv_bibitem_int
                \exp_args:Nee \arxiv_seed_citation:nn
                  { \seq_item:Nn \l_arxiv_bibitem_seq { 2 } }
                  { \int_use:N \l_arxiv_bibitem_int }
              }
          }
        \ior_close:N \g_arxiv_bbl_ior
      }
  }
\cs_new_protected:Npn \arxiv_seed_citation:nn #1#2
  { \cs_if_exist:cF { b@#1 } { \bibcite{#1}{#2} } }
\AtBeginDocument{\arxiv_seed_citations:}
\ExplSyntaxOff

\begin{document}
\maketitle

\begin{abstract}
In long-term persona-driven dialogue, interaction histories often exceed the context window of large language models. External agentic memory frameworks are therefore used to retain past information. Existing frameworks predominantly store objective facts while deferring persona-specific interpretation to response generation, during which role cues are easily diluted across long retrieved contexts. This article contributes a dialogue dataset, a dual-stream memory framework, and systematic evaluation. First, RoleMemo is constructed across 2,052 personas in 23 domains and histories up to 256k tokens, with separate training and evaluation splits over four reasoning tasks and separate retrieval metrics for objective facts and persona-conditioned interpretations (termed insights). Second, a dual-stream framework, \textsc{DualMem}, is proposed to derive persona-conditioned insights during memory construction. It builds linked factual and insight streams inside a unified memory bank, with a 4-billion-parameter constructor trained via supervised fine-tuning and reinforcement learning on RoleMemo. On the RoleMemo evaluation split, zero-shot baselines driven by 685-billion-parameter models capture factual details but rarely retain persona-conditioned insights. In contrast, \textsc{DualMem} outperforms all eight memory baselines in factual and insight retrieval as well as dialogue quality at lower estimated construction cost. Further analyses demonstrate $7.20\times$ history compression and consistent gains across construction models, retrieval depths, and judges.

\end{abstract}

\noindent\textbf{Keywords:} large language model agents, agentic memory construction, persona-driven dialogue, dual-stream memory, long-term evaluation, role consistency

\section{Introduction}
Conversational agents built on large language models (LLMs) are increasingly assigned persistent roles, including domain counselors, tutors, and specialized companions~\cite{xi2025scis_agents,zhang2025prime,wang2025coser,zhang2025omnicharacter}. Maintaining these roles across multiple sessions produces dialogue histories that often exceed the context window of LLMs. Moreover, task-relevant details within dialogue histories compete with casual conversation for limited model attention~\cite{longmemeval}. External agentic memory frameworks address these context and attention limits by extracting and storing past information in a memory bank. Most existing frameworks, however, treat memory construction as persona-agnostic summarization. Neutral events or user attributes are recorded, whereas persona-specific interpretation is deferred to response generation. This separation creates a structural mismatch between memory construction and downstream dialogue. Constructed memories optimize generic factual compression, whereas in-role responses require persona-conditioned synthesis across dispersed sessions.

\begin{figure}[t]
    \centering
    \includegraphics[trim=40pt 24pt 30pt 18pt, clip, width=0.78\linewidth]{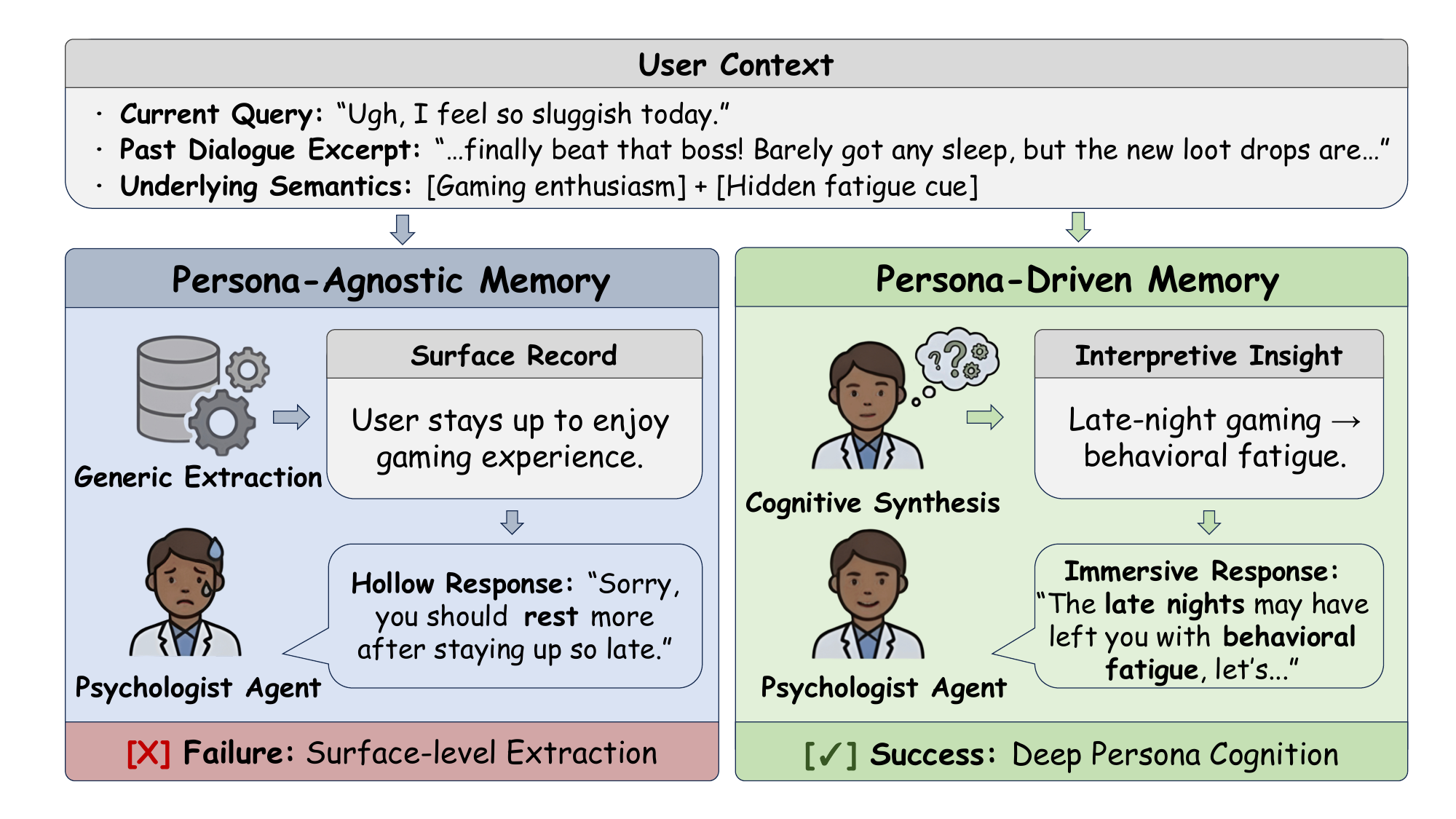}
    \caption{Persona-agnostic memory records neutral facts, deferring interpretation to response generation and often yielding generic replies. Dual-stream persona-driven memory derives persona-conditioned insights linked to grounding facts, enabling consistent in-role responses.}
    \label{fig:intro_fig}
\end{figure}

This requirement parallels cognitive accounts in which human memory is reconstructive rather than a neutral record of events~\cite{bartlett1995remembering}. Fig.~\ref{fig:intro_fig} illustrates this distinction in persona-driven dialogue. Persona-agnostic memory records only that an interlocutor stayed up late gaming. From the perspective of a psychologist persona, however, the agent interprets this behavior as accumulating fatigue. When memory stores only the raw event, persona-specific interpretation is deferred to response generation. During this stage, role cues are easily diluted across long retrieved contexts, consistent with observations in long-horizon memory evaluations~\cite{he2025madial,chen2026memeval}. Deriving interpretations during memory construction avoids this dilution, while explicit links to supporting facts preserve traceable evidence.

Research on persona-conditioned memory, however, remains constrained by existing datasets. Long-context memory datasets primarily focus on retrieving explicit details, such as dates or user preferences, without an assigned agent persona~\cite{locomo,memoryagentbench}. Conversely, role-playing datasets evaluate character style within short dialogues and rarely require synthesizing evidence across sessions~\cite{charactereval,characterbench}. Existing datasets therefore fail to pair long-horizon evidence with persona-specific interpretations, limiting both evaluation and memory-model training. To address this limitation, we construct RoleMemo, a long-term dialogue dataset comprising 20,244 queries across 2,052 personas in 23 domains, 1,702 topics, and histories from 32k to 256k tokens. Each instance pairs dispersed objective events (termed \textit{facts}) with a persona-conditioned interpretation (termed an \textit{insight}) across four reasoning tasks grounded in social cognition~\cite{epley2004perspective}. RoleMemo is partitioned into persona-disjoint training and evaluation sets, supporting both memory-model learning and multi-dimensional assessment of memory recall and response quality~\cite{charactereval}.

To enable persona-conditioned memory construction, we propose \textsc{DualMem}, a dual-stream agentic memory framework. Specifically, \textsc{DualMem} first extracts objective dialogue events as factual cognition, and then derives persona-conditioned interpretations from these facts as insight cognition. Both streams are stored in a unified memory bank, with each insight explicitly linked to its supporting facts. At inference time, retrieving an insight also brings back its linked facts to ground response generation. Based on this framework, we train a 4-billion-parameter memory model on the RoleMemo training set via supervised fine-tuning~\cite{sft} and reinforcement learning~\cite{deepseekr1}, yielding \textsc{DualMem-SFT} and \textsc{DualMem-RL}. On the RoleMemo evaluation set, we compare these trained models against a no-memory setting and eight agentic memory baselines. Zero-shot baselines driven by 685-billion-parameter models retrieve most explicit facts, yet rarely capture persona-conditioned insights. In contrast, our 4-billion-parameter \textsc{DualMem} models outperform all baselines across factual recall, insight recall, and downstream response quality at lower construction cost.\footnote{Code and data are publicly available at \url{https://github.com/Collab-Gen/RoleMemo}.}

Building on our preliminary conference version~\cite{rolememo2026}, this article formalizes the dual-stream workflow and conducts an in-depth investigation into three open questions. First, we examine whether alternative zero-shot constructors alone can resolve the interpretive bottleneck, alongside construction cost--quality trade-offs and downstream response-model selection. Second, we isolate the underlying mechanism by disentangling persona conditioning from dual-stream separation, complemented by retrieval-depth sensitivity and judge-reliability verification. Third, we diagnose practical system efficiency and limits by quantifying storage compression, similarity-search latency, and multi-fact retrieval completeness across the pipeline.

The main contributions of this work are summarized below:
\begin{itemize}
    \item \textbf{RoleMemo dataset.} We construct a long-term dialogue dataset spanning 2,052 personas across 23 domains and histories up to 256k tokens. Persona-disjoint splits pair dispersed facts with persona-conditioned insights for both memory-model training and evaluation.
    \item \textbf{\textsc{DualMem} framework.} We propose a dual-stream agentic memory framework that extracts factual cognition and derives linked insight cognition in a unified memory bank. Trained via SFT and RL, our 4B memory model outperforms 685B-driven zero-shot baselines at lower construction cost.
    \item \textbf{System-level evaluation.} We evaluate eight baseline frameworks, four construction models, and four response models to characterize construction cost, stream organization, retrieval depth, response-model choice, judge stability, multi-fact completeness, and retrieval efficiency.
\end{itemize}

\begingroup
\let\OrigIncludeGraphics\includegraphics
\renewcommand{\includegraphics}[2][]{\OrigIncludeGraphics[page=1, trim=20pt 20pt 28pt 20pt, clip, width=0.95\linewidth]{#2}}
\section{Related Work}
\subsection{Agentic Memory Frameworks}
LLM-based agents coordinate perception, planning, and action modules across multi-step interactions~\cite{xi2025scis_agents,wese2026scis,loraagent2026scis}. Once interaction histories exceed the context window, these agents also require an external memory module to retain and retrieve relevant past information~\cite{dpr2020,rag2020,vela2025published,conditional2025,gta2025,docretriever2026published,docrefrag2026}.

Recent agentic memory frameworks manage long-horizon histories through structural organization, memory compression, and policy learning. For structural organization, HiMem arranges concrete events and abstract summaries into a multi-level hierarchy~\cite{himem}, whereas MIRIX coordinates specialized memory stores under predefined schemas~\cite{mirix}. To control memory growth, SimpleMem and Mem0 extract compact factual records for lifelong memory management~\cite{simplemem,mem0}, and LightMem applies topic-based compression with offline consolidation~\cite{lightmem}. Beyond zero-shot prompting, Mem-$\alpha$ and MemAgent optimize memory-update policies via reinforcement learning using question-answering rewards~\cite{memalpha,memagent}.

Several frameworks further incorporate user modeling or pre-retrieval reasoning. Specifically, O-Mem maintains dynamic user profiles alongside episodic memories~\cite{omem}, while PreMem links factual, experiential, and subjective memories across sessions prior to retrieval~\cite{premem}. Nevertheless, these approaches center on profiling the user or associating events from a neutral standpoint. In contrast, \textsc{DualMem} interprets historical events from the perspective of an assigned agent persona, deriving persona-conditioned insights linked to supporting facts in a unified memory bank. A comparison with task-oriented verbal reflection methods such as Reflexion~\cite{shinn2023reflexion} is provided in Supporting Information.

\begin{figure}[t]
    \centering
    \includegraphics[page=1, trim=20pt 22pt 28pt 24pt, clip, width=0.95\linewidth]{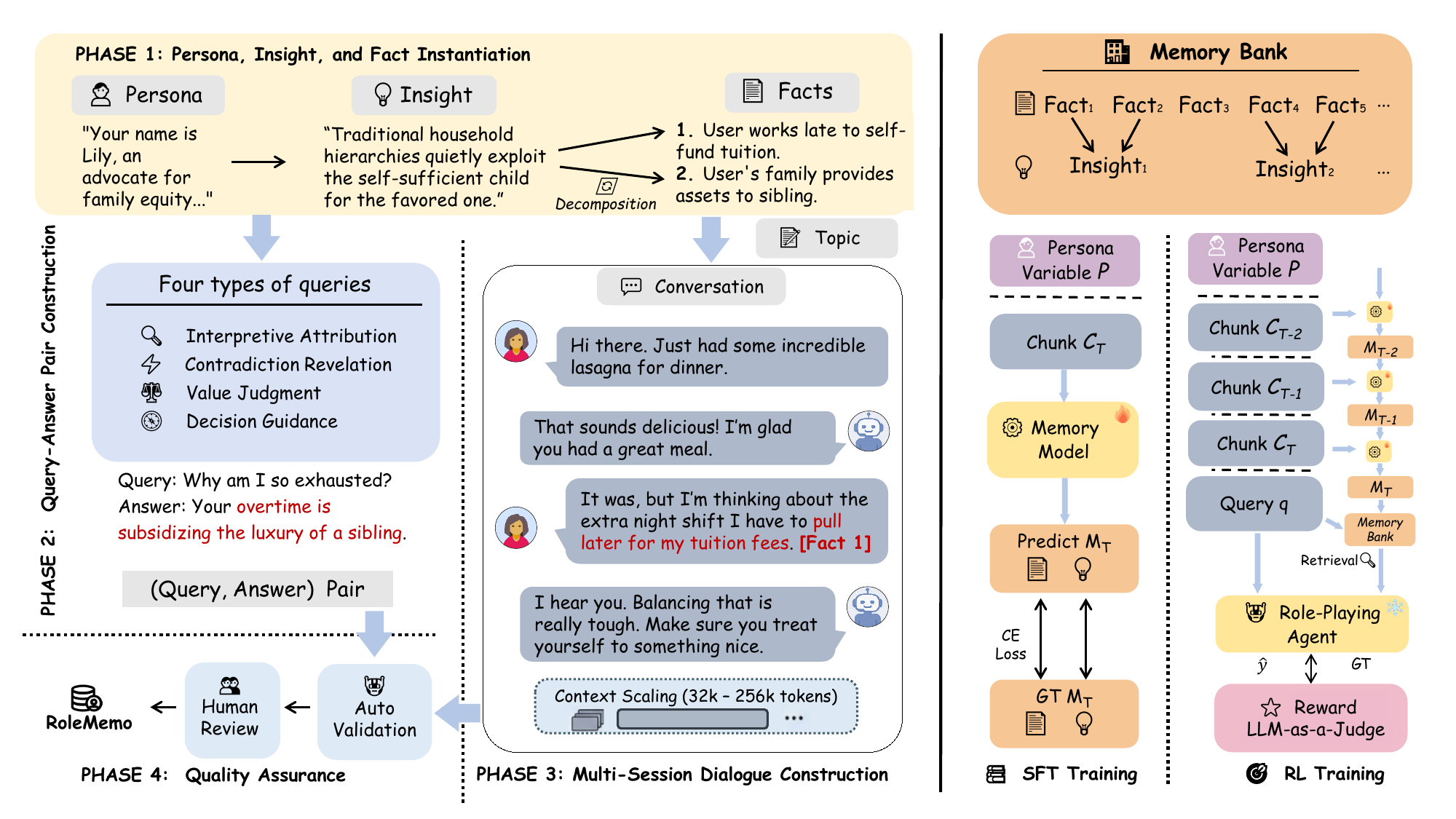}
    \caption{Overview of the RoleMemo dataset and \textsc{DualMem} framework. Left: Four-phase dataset pipeline pairing dispersed factual fragments with persona-conditioned insights across long conversations. Right: \textsc{DualMem} constructs linked factual and insight streams inside a unified memory bank and trains a 4B constructor via SFT and RL.}
    \label{fig:mainfig}
\end{figure}

\subsection{Long-Term Memory and Persona-Driven Dialogue Datasets}
Existing datasets for conversational agents have developed along two largely separate directions, focusing on either long-context memory retrieval or short-horizon persona fidelity. For long-context memory, LoCoMo, LongMemEval, and MemoryAgentBench evaluate explicit fact retention, temporal ordering, and multi-hop lookup across extended sessions~\cite{locomo,longmemeval,memoryagentbench}. Moving beyond explicit cues, EchoMem assesses implicit associations in long-term assistant dialogues~\cite{hu2026echomem}, while PrefEval and PersonaMem evaluate the tracking of explicit and implicit user preferences~\cite{prefeval,personamem,personamemv2}. In addition, MADial-Bench examines memory utilization in dialogue generation~\cite{he2025madial}, and ES-MemEval tracks evolving user states in emotional support~\cite{chen2026memeval}.

For persona-driven dialogue, recent studies on mixed-type and domain-specific conversation emphasize response adaptation across interaction goals~\cite{dialogue2025scis}. CharacterEval, CharacterBench, PersonaGym, and SocialBench assess role consistency, social behavior, and persona adherence~\cite{charactereval,characterbench,personagym,socialbench}, while DMT-RoleBench and DynSess extend evaluation to multi-turn and session-level dynamics~\cite{dmtrolebench,dynsess2026}. Overall, existing memory datasets target fact or user-preference tracking without agent-side persona interpretation, whereas persona datasets rarely require synthesizing evidence dispersed across extended multi-session histories. We construct RoleMemo to connect both directions, pairing long-horizon factual evidence with persona-conditioned insights for both memory-model training and evaluation.

\endgroup
\section{RoleMemo Dataset}
\label{sec:rolememo_dataset}
We introduce RoleMemo, a long-term Chinese dialogue dataset for training and evaluating persona-conditioned agentic memory. Answering its queries requires synthesizing dispersed facts from dialogue memory into persona-aligned insights rather than retrieving isolated turns. Table~\ref{tab:dataset_comparison} compares RoleMemo with representative memory datasets and benchmarks. As shown on the left of Fig.~\ref{fig:mainfig}, dataset construction follows a four-phase pipeline powered by DeepSeek-V3.2~\cite{deepseekv32}, with full prompts and generation parameters provided in Supporting Information.

\begin{table*}[htbp]
\centering
\footnotesize
\renewcommand{\arraystretch}{1.12}
\setlength{\tabcolsep}{2pt}

\caption{Comparison of RoleMemo with representative memory datasets and benchmarks. Persona counts include user profiles. Cross-session reasoning combines evidence across sessions, while persona interpretation and in-character evaluation concern the assigned agent persona. Fine-tuning refers to training data for memory construction. Context lengths are measured in tokens, with LoCoMo reporting the average length and RoleMemo reporting the maximum evaluation length (32k tokens for training).}
\label{tab:dataset_comparison}

\FitWidth{
\begin{tabular*}{\textwidth}{@{\extracolsep{\fill}}l r r r r c c c c@{}}
\toprule
\multirow{2}{*}{\textbf{Dataset}} &
\textbf{Persona} &
\textbf{Topic} &
\textbf{Context} &
\textbf{Total} &
\makecell{\textbf{Cross-}\\\textbf{Session}} &
\makecell{\textbf{Deep}\\\textbf{Persona}} &
\makecell{\textbf{In-}\\\textbf{Character}} &
\makecell{\textbf{LLM}\\\textbf{Fine-Tuning}} \\
&
\textbf{Count} &
\textbf{Count} &
\textbf{Length} &
\textbf{Query} &
\textbf{Reasoning} &
\textbf{Interpretation} &
\textbf{Evaluation} &
\textbf{Data} \\
\midrule
LoCoMo~\cite{locomo} & 100 & N/A & 9k & 7,512 & \checkmark & $\times$ & $\times$ & $\times$ \\
LongMemEval~\cite{longmemeval} & N/A     & N/A    & \textbf{1.5M} & 500    & \checkmark & $\times$   & $\times$   & $\times$ \\
MemoryAgentBench~\cite{memoryagentbench} & N/A     & N/A    & 1.44M& 2,071  & \checkmark & $\times$   & $\times$   & $\times$ \\
PrefEval~\cite{prefeval} & N/A & 20 & 100k & 3,000 & $\times$ & $\times$ & $\times$ & $\times$ \\
PersonaMem-v1~\cite{personamem} & 180 & 15 & 1.0M & 2,700 & \checkmark & $\times$ & $\times$ & $\times$ \\
PersonaMem-v2~\cite{personamemv2} & 1,000 & 335 & 128k & 5,000  & \checkmark & $\times$   & $\times$   & \checkmark \\
\midrule
\rowcolor{gray!15}
\textbf{RoleMemo (Ours)} & \textbf{2,052} & \textbf{1,702} & 256k & \textbf{20,244} & \textbf{\checkmark} & \textbf{\checkmark} & \textbf{\checkmark} & \textbf{\checkmark} \\
\bottomrule
\end{tabular*}
}

\end{table*}

\subsection{Persona, Insight, and Fact Instantiation}
\label{sec:persona_profiles}
We first instantiate 2,052 personas across 23 professional and social domains, specifying occupational backgrounds, personal histories, and value orientations (Supporting Information). Given that broad identity profiles alone do not expose concrete stances, each persona is further instantiated with specific viewpoints grounded in its background, yielding 26,636 target insights. For instance, an advocate for family equity holds the insight that ``self-sufficient children are exploited for favored siblings.''

To ground each insight in conversational memory, we generate discrete factual fragments that appear neutral in isolation yet acquire specific meaning from the persona's perspective. In the family-equity example, the paired fragments state that the interlocutor ``works late to self-fund tuition'' and that ``the family provides assets to a sibling.'' Together, these fact--insight pairs form the core data unit of RoleMemo, supplying both the evidential ground and the interpretive stance for downstream queries.

\subsection{Query--Answer Pair Construction}
\label{sec:query_answer_pairs}
From these fact--insight pairs, we construct queries and reference responses across four reasoning tasks motivated by social cognition theory~\cite{epley2004perspective}. Specifically, \textit{Interpretive Attribution} infers unstated motives from behavioral patterns, while \textit{Contradiction Revelation} detects inconsistencies between stated values and observed actions. In addition, \textit{Value Judgment} assesses situations according to the persona's ethical standards, and \textit{Decision Guidance} recommends concrete actions aligned with those principles. Each reference response integrates the supporting facts with the target insight to answer in character. In Fig.~\ref{fig:mainfig}, the query ``Why am I so exhausted?'' targets \textit{Interpretive Attribution}. Interpreting the dispersed facts together from the perspective of the family-equity persona yields the response ``Your overtime is subsidizing the luxury of a sibling.''

\subsection{Multi-Session Dialogue Construction}
\label{sec:conversation_histories}
We next embed the factual fragments into multi-session dialogues so that answering requires cross-session memory retrieval rather than local context matching. Drawing from 1,702 topics aligned with persona backgrounds, we generate dialogue blocks of 24 exchanges (48 utterances) between the persona and an interlocutor. To increase retrieval difficulty, each block incorporates multi-entity distractors on related themes. Target factual fragments are then woven into utterances so that they fit surrounding syntax while remaining incidental to the surface topic. Finally, interleaving evidence-bearing blocks with casual conversation at varying densities produces histories ranging from 32k to 256k tokens, with multiple queries per persona.

\subsection{Quality Assurance}
Four automated filtering stages retain only instances requiring both historical evidence and persona-specific interpretation. First, \textbf{insight specificity} verifies that the target insight depends on the assigned persona rather than generic domain common sense. Second, \textbf{memory necessity} removes queries that the role-playing agent can answer without dialogue history. Third, \textbf{difficulty control} enforces single-turn occurrence for each factual fragment, preventing repetition shortcuts. Fourth, \textbf{safety filtering} screens out violent, harmful, or privacy-sensitive content.

To verify these automated filters, we conduct human review on 500 randomly sampled instances across all four criteria, achieving strong agreement (Cohen's $\kappa = 0.83$). Applying all four filters retains 20,244 validated queries paired with their dialogue histories. Finally, we partition the dataset into persona-disjoint training (1,914 personas, 18,088 queries) and evaluation (138 personas, 2,156 queries) sets.

\section{DualMem Framework}
\subsection{Problem Formulation and Dual-Stream Memory Bank}
\label{sec:dual_memory_framework}
Sustaining coherent role-playing across extended dialogues requires interpreting past events from an assigned persona's perspective. To formalize this setting, we consider an interaction history $\mathcal{H}$, an assigned agent persona $p$, and a current query $q$. Given that $\mathcal{H}$ often exceeds the LLM context window, we partition it into $T$ sequential chunks $\mathcal{H} = \{C_1, \dots, C_T\}$. A memory construction model $f_\theta$ maps $(\mathcal{H}, p)$ into a structured memory bank $M$, from which dense retrieval selects a bounded subset of memories $\mathcal{R}(M, q)$ for a frozen response model $f_\phi$ to generate an in-role reply $\hat{y}$.

\textsc{DualMem} addresses the mismatch between generic factual compression and persona-conditioned reasoning by organizing $M$ into two linked streams, as shown on the right of Fig.~\ref{fig:mainfig}. Formally, we define $M = (\mathcal{F}, \mathcal{I}, \mathcal{E})$, where $\mathcal{F}$ stores the \textit{factual cognition} stream of objective events, entities, and semantic details, and $\mathcal{I}$ stores the \textit{insight cognition} stream of persona-conditioned interpretations derived from those facts. A directed edge set $\mathcal{E} \subseteq \mathcal{I} \times \mathcal{F}$ links each insight to its supporting facts. Storing both streams in a unified memory bank keeps persona-specific interpretations traceable to concrete evidence during retrieval and response generation.

\subsection{Incremental Memory Construction and Linked Retrieval}
\label{sec:memory_construction}
As detailed in Algorithm~\ref{alg:dualmem}, we operationalize the dual-stream bank through chunk-wise incremental construction followed by evidence-linked retrieval~\cite{memagent}. Starting from $M_{<1} = (\varnothing, \varnothing, \varnothing)$, at step $i$ the construction model $f_\theta$ processes dialogue chunk $C_i$, assigned persona $p$, and the accumulated memory bank $M_{<i}$ in a single pass. It first extracts salient objective events from $C_i$ as factual cognitions $F_i$. From the perspective of persona $p$, it then interprets $F_i$ alongside relevant prior memories in $M_{<i}$ to derive insight cognitions $I_i$ and their supporting links $E_i$, emitting $I_i = \varnothing$ whenever evidence is insufficient.

Across all $T$ chunks, the constructed updates $M_i = (F_i, I_i, E_i)$ accumulate into the unified bank $M = (\bigcup_i F_i, \bigcup_i I_i, \bigcup_i E_i)$. Given a query $q$, dense retrieval selects relevant memories from $M$ for the response model $f_\phi$:
\begin{equation}
\label{eq:memory_update}
\begin{aligned}
M_i &= (F_i, I_i, E_i) = f_\theta(C_i, M_{<i}, p), \\
\hat{y} &= f_\phi\big(p, q, \mathcal{R}(M, q)\big),
\end{aligned}
\end{equation}
where $\mathcal{R}(M, q)$ denotes the linked-retrieval operator. Specifically, $\mathcal{R}(M, q)$ first selects the top-$K$ memories $S_0$ by cosine similarity under the embedding encoder $\mathrm{emb}(\cdot)$ (used for all recall evaluations), and then appends unretrieved supporting facts linked to any retrieved insight to form the generation context $S$.

\begin{algorithm}[t]
\caption{Dual-Stream Incremental Memory Construction and Linked Retrieval}
\label{alg:dualmem}
\begin{algorithmic}[1]
\Require Dialogue chunks $\{C_1, \dots, C_T\}$, assigned persona $p$, query $q$, primary retrieval depth $K$, constructor $f_\theta$, response model $f_\phi$
\Ensure Unified memory bank $M = (\mathcal{F}, \mathcal{I}, \mathcal{E})$, primary retrieved set $S_0$, and in-role reply $\hat{y}$
\State Initialize $\mathcal{F} \leftarrow \varnothing$, $\mathcal{I} \leftarrow \varnothing$, $\mathcal{E} \leftarrow \varnothing$
\For{$i = 1$ to $T$}
    \State Generate $(F_i, I_i, E_i) \leftarrow f_\theta(C_i, M_{<i}, p)$, with $M_{<i} = (\mathcal{F}, \mathcal{I}, \mathcal{E})$
    \State Update factual stream $\mathcal{F} \leftarrow \mathcal{F} \cup F_i$
    \If{$I_i \neq \varnothing$}
        \State Update insight stream and links $\mathcal{I} \leftarrow \mathcal{I} \cup I_i$, $\mathcal{E} \leftarrow \mathcal{E} \cup E_i$
    \EndIf
\EndFor
\State Retrieve top-$K$ memories $S_0 \leftarrow \operatorname{TopK}_{m \in \mathcal{F} \cup \mathcal{I}} \cos\big(\mathrm{emb}(q), \mathrm{emb}(m)\big)$
\State Initialize generation context $S \leftarrow S_0$
\For{each retrieved insight $u \in S_0 \cap \mathcal{I}$}
    \State Append unretrieved supporting facts $S \leftarrow S \cup \{v \in \mathcal{F} \mid (u, v) \in \mathcal{E},\, v \notin S\}$
\EndFor
\State Generate in-role reply $\hat{y} \leftarrow f_\phi(p, q, S)$
\State \Return $M = (\mathcal{F}, \mathcal{I}, \mathcal{E}),\, S_0,\, \hat{y}$
\end{algorithmic}
\end{algorithm}

\subsection{Training Paradigms on RoleMemo}
\label{sec:training}
Rather than relying on large-scale zero-shot LLMs for memory construction, we train a compact 4B memory model $f_\theta$ on the RoleMemo training set. Specifically, we explore two training paradigms initialized from the same base model, namely supervised fine-tuning (SFT) and reinforcement learning (RL). Integrating the resulting constructors into our framework yields two distinct variants, denoted as \textsc{DualMem-SFT} and \textsc{DualMem-RL}.

Under SFT, we optimize $f_\theta$ for dual-stream generation through instruction tuning on chunk-level annotations from RoleMemo, pairing each chunk $C_i$ with reference factual cognitions $F_i$ and insight cognitions $I_i$. To prevent unsupported interpretations when $F_i$ and $M_{<i}$ lack sufficient evidence, we include negative instances whose target insight is set to empty ($I_i = \varnothing$). We maximize the conditional log-likelihood across $T$ chunks:
\begin{equation}
\label{eq:sft_loss}
\begin{aligned}
\mathcal{J}_{\text{SFT}}(\theta) = \sum_{i=1}^{T} \Big[&\log P_{\theta}(F_i \mid C_i, M_{<i}, p)\\
&+\log P_{\theta}(I_i, E_i \mid F_i, M_{<i}, p)\Big].
\end{aligned}
\end{equation}

Under RL, we align memory construction directly with end-to-end dialogue quality across multi-chunk trajectories~\cite{memagent,dapo}. Given a complete conversation history without intermediate supervision, $f_\theta$ sequentially constructs a full memory trajectory $\tau = \{M_i\}_{i=1}^T$. The frozen response model $f_\phi$ then generates $\hat{y}_\tau$ from the retrieved memories, and a scalar reward $R(\hat{y}_\tau)$ combines format compliance with four-dimensional role-playing quality scores~\cite{charactereval}. Treating each multi-chunk trajectory as a rollout, we sample $G=8$ rollouts per prompt, compute the group-normalized advantage $\hat{A}_\tau = (R(\hat{y}_\tau) - \mu_G) / (\sigma_G + \delta)$, and broadcast it across trajectory tokens to maximize the clipped surrogate objective with KL regularization:
\begin{equation}
\label{eq:rl_loss}
\begin{aligned}
\mathcal{J}_{\text{RL}}(\theta)
&= \mathbb{E}_{f_\theta}\!\Bigg[\frac{1}{|\tau|}\sum_{i,t}\min\!\Big(
 r_{i,t}\hat{A}_\tau,\\
&\qquad\mathrm{clip}(r_{i,t},1{-}\epsilon_l,1{+}\epsilon_h)\hat{A}_\tau\Big) - \beta D_{\text{KL}}(f_\theta \| f_{\text{ref}})\Bigg],
\end{aligned}
\end{equation}
where $r_{i,t}$ denotes the token-level importance sampling ratio, $\epsilon_l$ and $\epsilon_h$ are asymmetric clipping bounds, $\beta$ weights the KL penalty against the reference policy $f_{\text{ref}}$, and $|\tau|$ is the total trajectory token count. Section~\ref{sec:reliability} verifies reward-judge reliability against human annotators and an independent LLM judge.

\section{Experimental Setup}
\label{sec:experimental_setup}
\paragraph{Baselines and Shared Pipeline}
We conduct main experiments on the persona-disjoint RoleMemo evaluation set (138 personas, 2,156 queries) with 32k-token dialogue histories. We compare \textsc{DualMem-SFT} and \textsc{DualMem-RL} against NoMem (a context-only baseline that feeds the raw 32k-token history directly to the response model) and eight external agentic memory baselines, namely HiMem~\cite{himem}, MIRIX~\cite{mirix}, O-Mem~\cite{omem}, LightMem~\cite{lightmem}, SimpleMem~\cite{simplemem}, Mem0~\cite{mem0}, PreMem~\cite{premem}, and Mem-$\alpha$~\cite{memalpha}. All zero-shot memory baselines use DeepSeek-V3.2 (685B)~\cite{deepseekv32} as the memory constructor, whereas Mem-$\alpha$ uses its official RL-trained model. Alternative construction models are evaluated in Section~\ref{sec:driving_model_generalization}.

To isolate memory construction quality from retriever and generator variance, all methods share Qwen3-Embedding-0.6B~\cite{qwen3embedding} for dense cosine retrieval and Doubao (Doubao-1.5-pro-32k-character)\footnote{\url{https://www.doubao.com}} as the default response model. For each query, primary retrieval selects the top $K=10$ memories ($S_0$) for recall evaluation, and \textsc{DualMem} additionally appends unretrieved supporting facts linked to retrieved insights during response generation. Alternative retrieval depths and response models are examined in Sections~\ref{sec:scaling_and_depth} and~\ref{sec:downstream_models}.

\paragraph{Constructor Training Configuration}
Both \textsc{DualMem-SFT} and \textsc{DualMem-RL} initialize $f_\theta$ from Qwen3-4B~\cite{qwen3} and train on eight NVIDIA A800 GPUs. SFT uses a learning rate of $1 \times 10^{-5}$ with cosine decay, a warmup ratio of 0.05, an effective batch size of 32, and 1,000 optimization steps. RL uses a learning rate of $1 \times 10^{-6}$, 20 warmup steps, an effective batch size of 32, eight rollouts per prompt, 4,000-token chunks, and 500 optimization steps. Full hyperparameter tables are provided in Supporting Information.

\paragraph{Evaluation Metrics}
We evaluate both upstream memory quality and downstream role-playing response quality. Memory quality is measured via Recall@10 separately for ground-truth factual fragments (\textbf{Fact} recall) and target persona-conditioned interpretations (\textbf{Insight} recall). Given that constructed memories vary in surface phrasing across frameworks, we compute semantic matching with Qwen3-Embedding-0.6B and count a ground-truth item as recalled if its maximum cosine similarity to the top-10 retrieved memories $S_0$ reaches at least $0.70$, macro-averaged across queries.

Downstream response quality is evaluated along four dimensions adapted from CharacterEval~\cite{charactereval}. Specifically, information richness (\textit{Info.}) measures accurate integration of relevant factual details without extraneous noise, while logical quality (\textit{Logic}) assesses persona-grounded reasoning rather than generic neutral hedging. In addition, character consistency (\textit{Cons.}) evaluates alignment with the persona's identity, knowledge scope, and speaking style, and conversational attractiveness (\textit{Attr.}) measures natural human-like engagement while penalizing essay-like formatting or excessive verbosity. Given the persona profile, query, reference answer, and generated reply, GPT-5.1\footnote{\url{https://openai.com/index/gpt-5-1/}} scores each dimension on a 1--5 scale at temperature 0, averaged over three independent judge runs on fixed outputs. \textit{Overall} averages the four dimensions per query before averaging across queries, with full rubrics detailed in Supporting Information.

\section{Experimental Results}
\begin{table*}[htbp]
\centering
\small
\renewcommand{\arraystretch}{1.1}
\setlength{\tabcolsep}{3pt}
\caption{Memory construction quality (Recall@10) across four task types. $^{\dagger}$ marks fixed hierarchical memory schemas.}
\label{tab:memory_evaluation}
\FitWidth{%
\begin{tabular*}{\textwidth}{@{\extracolsep{\fill}}l*{10}{c}@{}}
\toprule
\multirow{2}{*}{Framework} & \multicolumn{2}{c}{Attribution} & \multicolumn{2}{c}{Contradiction} & \multicolumn{2}{c}{Judgment} & \multicolumn{2}{c}{Guidance} & \multicolumn{2}{c}{Average} \\
\cmidrule(lr){2-3} \cmidrule(lr){4-5} \cmidrule(lr){6-7} \cmidrule(lr){8-9} \cmidrule(lr){10-11}
 & Fact & Insight & Fact & Insight & Fact & Insight & Fact & Insight & Fact & Insight \\
\midrule
\rowcolor{gray!15} \multicolumn{11}{l}{\textbf{Baseline Agentic Memory Framework}} \\
Mem-$\alpha$$^{\dagger}$ & 0.15 & 0.05 & 0.23 & 0.10 & 0.21 & 0.10 & 0.21 & 0.09 & 0.20 & 0.08 \\
HiMem$^{\dagger}$ & 0.37 & 0.22 & 0.35 & 0.36 & 0.37 & 0.27 & 0.38 & 0.23 & 0.37 & 0.27 \\
MIRIX$^{\dagger}$ & 0.43 & 0.12 & 0.37 & 0.15 & 0.43 & 0.18 & 0.45 & 0.13 & 0.42 & 0.15 \\
LightMem & 0.70 & 0.31 & 0.72 & 0.35 & 0.68 & 0.39 & 0.65 & 0.29 & 0.69 & 0.33 \\
O-Mem$^{\dagger}$ & 0.70 & 0.27 & 0.66 & 0.38 & 0.70 & 0.35 & 0.66 & 0.30 & 0.68 & 0.33 \\
PreMem & 0.69 & 0.37 & 0.70 & 0.35 & 0.65 & 0.37 & 0.70 & 0.31 & 0.69 & 0.35 \\
SimpleMem & 0.69 & 0.35 & 0.70 & 0.41 & 0.70 & 0.48 & 0.71 & 0.41 & 0.70 & 0.41 \\
Mem0 & 0.74 & 0.30 & 0.72 & 0.36 & 0.74 & 0.45 & 0.76 & 0.34 & 0.74 & 0.36 \\
\midrule
\rowcolor{gray!15} \multicolumn{11}{l}{\textbf{\textsc{DualMem} Framework}} \\
\textsc{DualMem-SFT} & 0.76 & 0.69 & \textbf{0.77} & 0.61 & 0.74 & 0.65 & 0.77 & 0.65 & 0.76 & 0.65 \\
\textsc{DualMem-RL} & \textbf{0.80} & \textbf{0.78} & 0.74 & \textbf{0.71} & \textbf{0.75} & \textbf{0.76} & \textbf{0.79} & \textbf{0.67} & \textbf{0.77} & \textbf{0.73} \\
\bottomrule
\end{tabular*}%
}

\end{table*}

\subsection{Memory Quality and Construction Cost}
\label{sec:memory_quality}
We first evaluate upstream memory construction quality and cost on the RoleMemo evaluation set (32k-token histories) under the shared Qwen3-Embedding-0.6B retriever. Table~\ref{tab:memory_evaluation} compares Fact and Insight Recall@10 across eight agentic memory baselines and our two \textsc{DualMem} variants over all four reasoning tasks.

\paragraph{Factual and Insight Recall}
Under the shared retrieval protocol, fixed-schema frameworks exhibit lower factual retention, with Mem-$\alpha$ obtaining 0.20 average fact recall and HiMem and MIRIX reaching 0.37--0.42. This drop likely reflects rigid schema constraints or, for Mem-$\alpha$, task-format mismatch with its official model. O-Mem reaches 0.68, and non-hierarchical baselines achieve 0.69--0.74. By comparison, \textsc{DualMem-SFT} and \textsc{DualMem-RL} attain 0.76 and 0.77, outperforming all DeepSeek-V3.2-driven zero-shot baselines.

High factual recall alone does not resolve interpretive queries. The strongest baseline reaches only 0.41 average insight recall, whereas \textsc{DualMem-SFT} and \textsc{DualMem-RL} achieve 0.65 and 0.73, respectively. Trajectory-level RL optimization adds a $+0.08$ gain over chunk-level SFT. A task-wise breakdown further shows that \textit{Decision Guidance} is the most challenging category for \textsc{DualMem-RL}. On this task, \textsc{DualMem-RL} records 0.67 insight recall versus its 0.73 average, while fact recall stays consistent across tasks. Inferring action recommendations from indirectly related facts poses a harder synthesis problem, likely because such decisions lack explicit lexical or entity anchors across sessions.

\paragraph{Construction Cost versus Insight Recall}
We next evaluate the trade-off between memory-construction cost and full-evaluation Insight Recall@10, normalized per 100,000 history tokens across 20 shared evaluation histories. Baseline API cost estimates apply DeepSeek-V3.2 gateway pricing to recorded input, output, and cached-token usage. For \textsc{DualMem}, measured A100 runtime is priced at CNY 3.45 per GPU-hour using a standard A100 40~GB cloud listing.\footnote{Pricing reference: CoreShub A100 PCIe 40~GB cloud listing (\url{https://coreshub.cn/}). USD equivalents use the November 4, 2026 central parity rate of CNY 6.718 per USD from the State Administration of Foreign Exchange (\url{https://www.safe.gov.cn/}).} Full measurement assumptions and hardware details appear in Supporting Information.

\begin{figure}[t]
    \centering
    \includegraphics[width=0.78\linewidth]{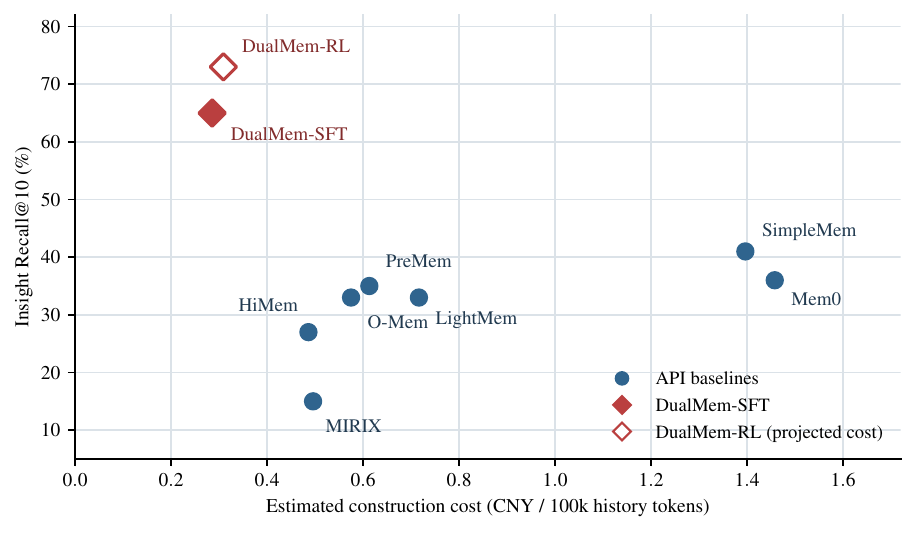}
    \caption{Normalized memory-construction cost per 100,000 history tokens versus Insight Recall@10. The hollow marker indicates projected RL cost under SFT batch throughput. LightMem excludes CPU preprocessing.}
    \label{fig:cost_insight}
\end{figure}

As shown in Fig.~\ref{fig:cost_insight}, zero-shot API baselines incur CNY 0.486--1.458 per 100,000 history tokens while remaining at or below 0.41 insight recall. In contrast, \textsc{DualMem-SFT} achieves 0.65 insight recall at CNY 0.286, and \textsc{DualMem-RL} reaches 0.73 at a projected cost of CNY 0.309 under parallel batch execution. Training a compact 4B dual-stream constructor therefore improves interpretive recall while lowering per-history construction cost, excluding one-off training cost.

\subsection{Downstream Conversational Quality and Ablations}
Having established upstream memory recall gains, we next examine whether these improvements translate into higher-quality persona-driven dialogue under the shared Doubao response model. As reported in Table~\ref{tab:roleplay_evaluation}, NoMem obtains an Overall score of 3.76, while external persona-agnostic baselines cluster tightly between 3.94 and 4.00 despite their competitive factual recall. By contrast, \textsc{DualMem-SFT} and \textsc{DualMem-RL} reach 4.14 and 4.16 Overall, respectively. Specifically, \textsc{DualMem-RL} attains 4.22 in information richness and 3.78 in logical quality, surpassing Mem0, the strongest baseline in Overall, by 0.12 and 0.23 points, while raising character consistency to 4.37 and conversational attractiveness to 4.27. Comparable factual retention alone is therefore insufficient for consistent in-role replies without explicit persona-conditioned insights. To verify that this advantage does not depend solely on the DeepSeek-V3.2 data generator, we evaluate a held-out subset of 20 disjoint personas and 200 queries regenerated by Claude-Sonnet-4.6.\footnote{\url{https://www.anthropic.com/claude}} Under the identical pipeline, \textsc{DualMem-RL} achieves 0.78 Insight Recall@10 and 4.15 Overall quality, compared with at most 0.38 and 3.95 among baselines, with full per-dimension scores provided in Supporting Information.

\begin{table}[htbp]
\centering
\small
\renewcommand{\arraystretch}{1.08}
\setlength{\tabcolsep}{10pt}
\caption{Persona-driven dialogue quality on RoleMemo. Info., Logic, Cons., and Attr. denote information richness, logical quality, character consistency, and conversational attractiveness, respectively. Overall averages the four dimensions per query before averaging across queries.}
\label{tab:roleplay_evaluation}
\begin{tabular}{@{}lccccc@{}}
\toprule
Framework & Info. & Logic & Cons. & Attr. & Overall \\
\midrule
\rowcolor{gray!15} \multicolumn{6}{l}{\textbf{Base Setting}} \\
NoMem & 3.65 & 3.29 & 4.08 & 4.02 & 3.76 \\
\midrule
\rowcolor{gray!15} \multicolumn{6}{l}{\textbf{Baseline Agentic Memory Framework}} \\
Mem-$\alpha$$^{\dagger}$ & 4.05 & 3.51 & 4.15 & 4.08 & 3.95 \\
HiMem$^{\dagger}$ & 4.05 & 3.49 & 4.13 & 4.08 & 3.94 \\
MIRIX$^{\dagger}$ & 4.06 & 3.54 & 4.16 & 4.13 & 3.97 \\
LightMem & 4.07 & 3.55 & 4.19 & 4.13 & 3.99 \\
O-Mem$^{\dagger}$ & 4.07 & 3.54 & 4.17 & 4.12 & 3.98 \\
PreMem & 4.09 & 3.56 & 4.18 & 4.13 & 3.99 \\
SimpleMem & 4.10 & 3.53 & 4.15 & 4.13 & 3.98 \\
Mem0 & 4.10 & 3.55 & 4.18 & 4.15 & 4.00 \\
\midrule
\rowcolor{gray!15} \multicolumn{6}{l}{\textbf{\textsc{DualMem} Framework}} \\
\textsc{DualMem-SFT} & 4.18 & 3.77 & 4.35 & 4.26 & 4.14 \\
\textsc{DualMem-RL} & \textbf{4.22} & \textbf{3.78} & \textbf{4.37} & \textbf{4.27} & \textbf{4.16} \\
\quad $\llcorner$ \textit{w/o Insight} & 4.12 & 3.57 & 4.19 & 4.16 & 4.01 \\
\quad $\llcorner$ \textit{w/o Fact} & 3.98 & 3.64 & 4.25 & 4.15 & 4.01 \\
\quad $\llcorner$ \textit{w/o Training} & 4.12 & 3.62 & 4.12 & 4.19 & 4.01 \\
\bottomrule
\end{tabular}

\vspace{-5pt}
\end{table}

To isolate the contributions of constructor training and each memory stream, Table~\ref{tab:roleplay_evaluation} also reports three ablation variants of \textsc{DualMem-RL}. First, the \textit{w/o Training} variant replaces the trained constructor with base Qwen3-4B, reducing Overall quality from 4.16 to 4.01. Second, removing the insight stream in \textit{w/o Insight} lowers logical quality from 3.78 to 3.57, close to persona-agnostic Mem0 at 3.55. Third, dropping the factual stream and its evidence links in \textit{w/o Fact} reduces information richness from 4.22 to 3.98 and character consistency to 4.25. Together, these ablations suggest that constructor training and both memory streams play complementary roles, with the factual stream supporting evidential coverage and the insight stream driving inferential depth.

\subsection{Generalization Across Construction Models}
\label{sec:driving_model_generalization}
To test whether alternative zero-shot constructors eliminate the interpretive bottleneck, we re-evaluate seven baseline frameworks across four construction models, namely DeepSeek-V3.2, GPT-5.4,\footnote{\url{https://openai.com/index/introducing-gpt-5-4/}} Gemini-3.1-pro,\footnote{\url{https://deepmind.google/models/model-cards/gemini-3-1-pro/}} and Qwen3-max. The retriever, response model, and GPT-5.1 judge remain fixed, with GPT-5.4 paired with the GPT-5.1 judge to avoid same-model self-evaluation. Mem-$\alpha$ is omitted because its policy is tied to its official RL-trained model.

\begin{table*}[htbp]
\centering
\small
\renewcommand{\arraystretch}{1.08}
\setlength{\tabcolsep}{5pt}
\caption{Sensitivity to the memory construction model. Each model group reports Insight Recall@10 and the overall persona-driven dialogue score. Additional factual-recall results appear in Supporting Information (Appendix~\ref{appendix:exp_driving_model_generalization}).}
\label{tab:driver_summary}
\FitWidth{%
\begin{tabular*}{\textwidth}{@{\extracolsep{\fill}}lcccccccc@{}}
\toprule
\multirow{2}{*}{Framework} & \multicolumn{2}{c}{DeepSeek-V3.2} & \multicolumn{2}{c}{GPT-5.4} & \multicolumn{2}{c}{Gemini-3.1-pro} & \multicolumn{2}{c}{Qwen3-max} \\
\cmidrule(lr){2-3}\cmidrule(lr){4-5}\cmidrule(lr){6-7}\cmidrule(lr){8-9}
 & Insight & Overall & Insight & Overall & Insight & Overall & Insight & Overall \\
\midrule
HiMem & 0.27 & 3.94 & 0.26 & 3.96 & 0.25 & 3.92 & 0.25 & 3.94 \\
MIRIX & 0.15 & 3.97 & 0.19 & 4.00 & 0.15 & 4.02 & 0.09 & 3.95 \\
SimpleMem & 0.41 & 3.98 & 0.39 & 3.96 & 0.42 & 3.98 & 0.40 & 3.97 \\
LightMem & 0.33 & 3.99 & 0.32 & 3.98 & 0.32 & 3.99 & 0.39 & 4.01 \\
O-Mem & 0.33 & 3.98 & 0.31 & 4.05 & 0.32 & 3.97 & 0.30 & 3.96 \\
PreMem & 0.35 & 3.99 & 0.33 & 4.03 & 0.36 & 3.99 & 0.32 & 3.95 \\
Mem0 & 0.36 & 4.00 & 0.37 & 4.02 & 0.36 & 3.99 & 0.33 & 3.98 \\
\bottomrule
\end{tabular*}%
}
\end{table*}

Table~\ref{tab:driver_summary} shows that the highest baseline Insight Recall@10 across all four construction models ranges only from 0.39 to 0.42, well below the 0.73 achieved by \textsc{DualMem-RL}. Corresponding Overall dialogue scores span 3.92--4.05, compared with 4.16 for \textsc{DualMem-RL}, with per-model factual recall reported in Supporting Information. Switching to alternative zero-shot constructors alone therefore leaves the insight bottleneck intact. Combined with the controlled ablations in Section~\ref{sec:memory_representation}, these results indicate that explicit dual-stream decoupling and dedicated construction optimization both contribute to resolving this interpretive bottleneck. Changing the upstream zero-shot constructor alone cannot substitute for structured memory construction when persona-conditioned abstraction is required.

\subsection{External Factual Transfer and Blind Insight Quality}
\label{sec:locomo_generalization}
\label{sec:insight_quality}
To test whether RoleMemo training overfits to persona-specific tasks, we evaluate external factual transfer on LoCoMo~\cite{locomo} using official answer F1. Under the same \textsc{DualMem} prompt, we compare untrained Qwen3-4B and Qwen3-8B against our 4B \textsc{DualMem-SFT} and \textsc{DualMem-RL} constructors across four question categories. As reported in Table~\ref{tab:locomo_generalization}, Overall F1 rises from 30.0 for base Qwen3-4B to 32.5 for \textsc{DualMem-SFT} and 34.0 for \textsc{DualMem-RL}, driven largely by a gain in Multi-hop F1 from 23.9 to 32.1. Notably, 4B \textsc{DualMem-RL} slightly surpasses untrained Qwen3-8B at 33.7 Overall F1, although its Temporal F1 remains lower at 20.2 versus 22.9. This contrast reflects that RoleMemo training strengthens cross-session multi-hop association rather than explicit chronological tracking, pointing to temporal anchoring as a future extension. A separate check on LoCoMo shows that augmenting O-Mem and PreMem with prompt-based insights shifts overall F1 only from 38.9 to 39.0 and 37.9 to 38.1. Individual categories fluctuate by up to 2.9 points, with full breakdowns in Supporting Information.

\begin{table}[htbp]
\centering
\footnotesize
\setlength{\tabcolsep}{9pt}
\caption{LoCoMo answer F1 (\%). Overall averages scores across all questions. Best scores are in \textbf{bold}.}
\label{tab:locomo_generalization}
\renewcommand{\arraystretch}{1.08}
\begin{tabular}{@{}lccccc@{}}
\toprule
\textbf{Model} & \textbf{Multi-hop} & \textbf{Temporal} & \textbf{Open-domain} & \textbf{Single-hop} & \textbf{Overall} \\
\midrule
Qwen3-4B & 23.9 & 18.6 & \textbf{17.9} & 37.8 & 30.0 \\
Qwen3-8B & 28.9 & \textbf{22.9} & 15.3 & 41.6 & 33.7 \\
\textsc{DualMem-SFT} & 30.1 & 18.8 & 16.8 & 40.3 & 32.5 \\
\textsc{DualMem-RL} & \textbf{32.1} & 20.2 & 17.5 & \textbf{41.8} & \textbf{34.0} \\
\bottomrule
\end{tabular}
\end{table}

To complement reference-based recall, we also evaluate insight content directly without reference annotations. Given only the persona profile, relevant dialogue excerpts, and anonymized candidate insights, GPT-5.1 scores persona plausibility, evidential grounding, and specificity on a 1--5 scale. As shown in Table~\ref{tab:insight_quality}, \textsc{DualMem-SFT} and \textsc{DualMem-RL} achieve average scores of 4.57 and 4.62, outperforming insight-augmented O-Mem$^{\ast}$ at 4.26 and PreMem$^{\ast}$ at 4.29 across all three dimensions and closely approaching the 4.67 score of RoleMemo reference insights.

\begin{table}[htbp]
\centering
\footnotesize
\setlength{\tabcolsep}{9pt}
\renewcommand{\arraystretch}{1.08}
\caption{Annotation-blind insight quality scored by GPT-5.1 on a 1--5 scale. GT denotes RoleMemo ground-truth insights.}
\label{tab:insight_quality}
\begin{tabular}{@{}lcccc@{}}
\toprule
\textbf{Method} & \textbf{Persona plausibility} & \textbf{Evidential grounding} & \textbf{Specificity} & \textbf{Average} \\
\midrule
O-Mem$^{\ast}$         & 4.25 & 4.29 & 4.24 & 4.26 \\
PreMem$^{\ast}$        & 4.30 & 4.26 & 4.32 & 4.29 \\
\textsc{DualMem-SFT}   & 4.58 & 4.55 & 4.57 & 4.57 \\
\textsc{DualMem-RL}    & 4.62 & 4.60 & 4.63 & \textbf{4.62} \\
\midrule
RoleMemo GT & 4.67 & 4.70 & 4.65 & 4.67 \\
\bottomrule
\end{tabular}
\end{table}

\subsection{Memory Storage and Retrieval Efficiency}
\label{sec:system_efficiency}
Beyond the offline construction cost analyzed in Section~\ref{sec:memory_quality}, we evaluate whether dual-stream storage and linked-fact expansion introduce online storage or retrieval overhead. Table~\ref{tab:system_efficiency} evaluates all ten settings on the same 20 shared evaluation histories, with NoMem-Top10 retrieving directly from raw dialogue turns under the shared top-10 protocol.

\begin{table}[htbp]
\centering
\small
\setlength{\tabcolsep}{7pt}
\renewcommand{\arraystretch}{1.08}
\caption{Memory storage and retrieval efficiency across 20 shared evaluation histories from the 32k-token DeepSeek bucket (averaging 20,114 Qwen3-Embedding tokens and 291 multi-evidence queries). Memories denotes the average number of deduplicated memories in the retrieval pool per history, whereas Mem. Tokens counts all raw constructed memories before deduplication (averaging 62.9 and 62.5 raw memories for \textsc{DualMem-RL} and \textsc{DualMem-SFT}). Compression divides raw history tokens by Mem. Tokens. Retrieved tokens measure the average retrieved memory context $S$ per query, including linked facts in \textsc{DualMem}, while NoMem-Top10 retrieves directly from raw dialogue turns (averaging 20,113 stored tokens) under the same top-10 protocol. Search latency measures single-thread top-10 cosine similarity search on an AMD EPYC 7542 CPU, with P50 and P95 denoting median and 95th-percentile latency.}
\label{tab:system_efficiency}
\begin{tabular}{@{}lrrrrrr@{}}
\toprule
 & & & & & \multicolumn{2}{c@{}}{Search Latency (ms)} \\
\cmidrule(l){6-7}
Method & Memories & Mem. Tokens & Compression & Retrieved Tokens & P50 & P95 \\
\midrule
NoMem-Top10 & 354.6 & 20,113 & $1.00\times$ & 649.7 & 0.0870 & 0.1102 \\
HiMem & 113.5 & 4,653 & $4.32\times$ & 317.6 & 0.0316 & 0.0434 \\
MIRIX & \textbf{28.4} & 3,163 & $6.36\times$ & 1,220.0 & \textbf{0.0128} & \textbf{0.0165} \\
O-Mem & 139.1 & 4,610 & $4.36\times$ & 420.5 & 0.0408 & 0.0520 \\
LightMem & 344.0 & 7,300 & $2.76\times$ & 299.5 & 0.0879 & 0.1111 \\
SimpleMem & 480.6 & 25,285 & $0.80\times$ & 603.2 & 0.1155 & 0.1505 \\
Mem0 & 201.0 & 3,264 & $6.16\times$ & \textbf{219.1} & 0.0537 & 0.0687 \\
PreMem & 162.4 & 4,000 & $5.03\times$ & 353.3 & 0.0456 & 0.0602 \\
\midrule
\textsc{DualMem-SFT} & 50.5 & \textbf{2,549} & $\mathbf{7.89\times}$ & 684.9 & 0.0177 & 0.0233 \\
\textsc{DualMem-RL} & 35.3 & 2,792 & $7.20\times$ & 595.8 & 0.0146 & 0.0187 \\
\bottomrule
\end{tabular}
\end{table}

Three runtime dimensions are compared in Table~\ref{tab:system_efficiency}. First, the compression ratio is defined as raw history tokens divided by stored memory tokens. \textsc{DualMem-SFT} and \textsc{DualMem-RL} achieve the highest compression at $7.89\times$ and $7.20\times$, storing only 50.5 and 35.3 memories per history. In contrast, the five high-recall baselines (O-Mem, PreMem, Mem0, LightMem, and SimpleMem) store 139.1 to 480.6 memories and achieve only $0.80\times$ to $6.16\times$ compression. Second, search latency measures the top-10 cosine similarity search time over pre-encoded memory vectors. Query encoding time is excluded because it is identical across all methods. Owing to its smaller memory pool, \textsc{DualMem-RL} achieves a median search latency of 0.0146~ms, running $2.8\times$ to $7.9\times$ faster than these five baselines at 0.0408 to 0.1155~ms. Although MIRIX searches a smaller pool of 28.4 memories, its coarse summaries substantially lower recall in Table~\ref{tab:memory_evaluation}. Third, retrieved tokens measure the average memory context $S$ passed to the response model per query, including linked facts appended by \textsc{DualMem}. With automatic fact expansion included, \textsc{DualMem-RL} averages 595.8 retrieved tokens per query, exceeding five baselines (219.1 to 420.5 tokens) while remaining comparable to SimpleMem at 603.2 and below NoMem-Top10 at 649.7 and MIRIX at 1,220.0. Together with Fig.~\ref{fig:cost_insight}, these results confirm that a compact dual-stream constructor improves recall while reducing construction cost, storage size, and search latency.

\section{Discussion}
\subsection{Reliability of LLM-Based Evaluation}
\label{sec:reliability}
Since GPT-5.1 serves as both the RL reward judge and the primary evaluation judge, we verify its reliability along three dimensions, namely human--LLM correlation, cross-judge stability, and repeated-call variance. For human--LLM correlation, two independent annotators score anonymized responses on a 200-query random sample from the evaluation set under the same rubric used by GPT-5.1 at temperature 0. Averaged across the four quality dimensions, inter-annotator Pearson correlation reaches $r=0.88$, while correlations between each annotator and GPT-5.1 reach $r=0.82$ and $r=0.84$, with the full pairwise matrix provided in Supporting Information.

For cross-judge stability, we re-score NoMem, O-Mem, and \textsc{DualMem-RL} on the same 200 queries using Gemini-3.1-pro at temperature 0. As shown in Table~\ref{tab:cross_judge}, per-dimension means between the two judges differ by at most 0.05 points, and method rankings remain identical across every dimension.

\begin{table*}[htbp]
\centering
\small
\setlength{\tabcolsep}{5pt}
\renewcommand{\arraystretch}{1.08}
\caption{Cross-judge stability of GPT-5.1 and Gemini-3.1-pro on the 200-query reliability subset. Per-dimension means differ by at most 0.05 points and preserve identical method rankings across every dimension. Quality abbreviations follow Table~\ref{tab:roleplay_evaluation}.}
\label{tab:cross_judge}
\FitWidth{%
\begin{tabular*}{\textwidth}{@{\extracolsep{\fill}}llcccc@{}}
\toprule
\textbf{Framework} & \textbf{Judge} & \textbf{Info.} & \textbf{Logic} & \textbf{Cons.} & \textbf{Attr.} \\
\midrule
\multirow{2}{*}{NoMem}
 & GPT-5.1        & 3.66 & 3.31 & 4.10 & 4.04 \\
 & Gemini-3.1-pro & 3.70 & 3.30 & 4.06 & 4.09 \\
\midrule
\multirow{2}{*}{O-Mem}
 & GPT-5.1        & 4.11 & 3.58 & 4.16 & 4.14 \\
 & Gemini-3.1-pro & 4.12 & 3.63 & 4.19 & 4.17 \\
\midrule
\multirow{2}{*}{\textsc{DualMem-RL}}
 & GPT-5.1        & 4.24 & 3.82 & 4.40 & 4.29 \\
 & Gemini-3.1-pro & 4.28 & 3.80 & 4.44 & 4.30 \\
\bottomrule
\end{tabular*}%
}

\end{table*}

Finally, to measure repeated-call variance on fixed outputs, Table~\ref{tab:std} reports the standard deviation of Overall scores across three independent GPT-5.1 runs, including the insight-augmented baselines denoted by $^{\ast}$. Run-to-run standard deviations of Overall means remain at or below 0.03 across all 15 evaluated settings, well below the performance margins between \textsc{DualMem-RL} and the baselines.

\begin{table}[htbp]
\centering
\small
\renewcommand{\arraystretch}{1.15}
\setlength{\tabcolsep}{4pt}
\caption{Standard deviation of the Overall dialogue score across three independent GPT-5.1 judge runs. $^{\ast}$ denotes insight-augmented baselines (Supporting Information, Appendix~\ref{appendix:prompt_engineering}, and Table~\ref{tab:insight_quality}).}
\label{tab:std}
\begin{tabular}{@{}ccccccccc@{}}
\toprule
NoMem & Mem-$\alpha$ & HiMem & MIRIX & LightMem & O-Mem & PreMem & SimpleMem & Mem0 \\
\midrule
0.02 & 0.03 & 0.03 & 0.02 & 0.02 & 0.02 & 0.02 & 0.03 & 0.02 \\
\bottomrule
\end{tabular}
\par\smallskip
\begin{tabular}{@{}cccccc@{}}
\toprule
O-Mem$^{\ast}$ & PreMem$^{\ast}$ & \textsc{DualMem-SFT} & \textsc{DualMem-RL} & \textit{w/o Insight} & \textit{w/o Fact} \\
\midrule
0.03 & 0.03 & 0.02 & 0.02 & 0.02 & 0.03 \\
\bottomrule
\end{tabular}

\vspace{-5pt}
\end{table}

\subsection{Persona Conditioning and Dual-Stream Organization}
\label{sec:memory_representation}
To disentangle the effect of supplying persona context from the structural choice of separating facts and insights, Table~\ref{tab:ablation_transfer} compares three construction configurations across O-Mem, PreMem, and \textsc{DualMem-RL} under a shared top-10 retrieval budget. Specifically, \textit{None} omits persona context during construction, whereas \textit{Merged} supplies the persona within a single stream that combines compatible memories without distinguishing facts from insights. In contrast, \textit{Separated} explicitly constructs linked factual and insight streams.

\begin{table}[htbp]
\centering
\small
\renewcommand{\arraystretch}{1.1}
\setlength{\tabcolsep}{2pt}
\caption{Persona conditioning and memory organization on RoleMemo with ten retrieved memories. None omits the persona, while Merged and Separated use persona-aware construction. For baselines, $^{\ddagger}$ adds the persona and $^{\ast}$ adds separated insights. Quality dimensions follow Table~\ref{tab:roleplay_evaluation}.}
\label{tab:ablation_transfer}
\FitWidth{%
\begin{tabular*}{\linewidth}{@{\extracolsep{\fill}}llccccc@{}}
\toprule
Framework & Setting & Info. & Logic & Cons. & Attr. & Overall \\
\midrule
O-Mem & None & 4.07 & 3.54 & 4.17 & 4.12 & 3.98 \\
O-Mem$^{\ddagger}$ & Merged & 4.04 & 3.62 & 4.18 & 4.14 & 4.00 \\
O-Mem$^{\ast}$ & Separated & 4.15 & 3.67 & 4.29 & 4.17 & \textbf{4.07} \\
\midrule
PreMem & None & 4.09 & 3.56 & 4.18 & 4.13 & 3.99 \\
PreMem$^{\ddagger}$ & Merged & 4.07 & 3.58 & 4.22 & 4.13 & 4.00 \\
PreMem$^{\ast}$ & Separated & 4.11 & 3.61 & 4.25 & 4.17 & \textbf{4.04} \\
\midrule
\textsc{DualMem-RL} & None & 4.10 & 3.56 & 4.16 & 4.13 & 3.99 \\
\textsc{DualMem-RL} & Merged & 4.11 & 3.60 & 4.20 & 4.19 & 4.03 \\
\textsc{DualMem-RL} & Separated & 4.22 & 3.78 & 4.37 & 4.27 & \textbf{4.16} \\
\bottomrule
\end{tabular*}%
}
\end{table}

Adding persona context within a merged stream produces only modest gains of 0.01 to 0.04 Overall, lifting \textsc{DualMem-RL} from 3.99 to 4.03 and O-Mem from 3.98 to 4.00. Separating factual records from persona-conditioned insights yields substantially larger improvements, raising Overall quality to 4.07 for O-Mem$^{\ast}$, 4.04 for PreMem$^{\ast}$, and 4.16 for full \textsc{DualMem-RL}. Explicit structural decoupling, rather than persona prompting alone, is therefore associated with substantially larger gains in preserving actionable interpretations alongside concrete factual evidence.

\subsection{Context-Length Scaling and Retrieval Depth}
\label{sec:scaling_and_depth}
\label{sec:retrieval_depth}
\begin{figure}[htbp]
    \centering
    \includegraphics[width=0.72\linewidth]{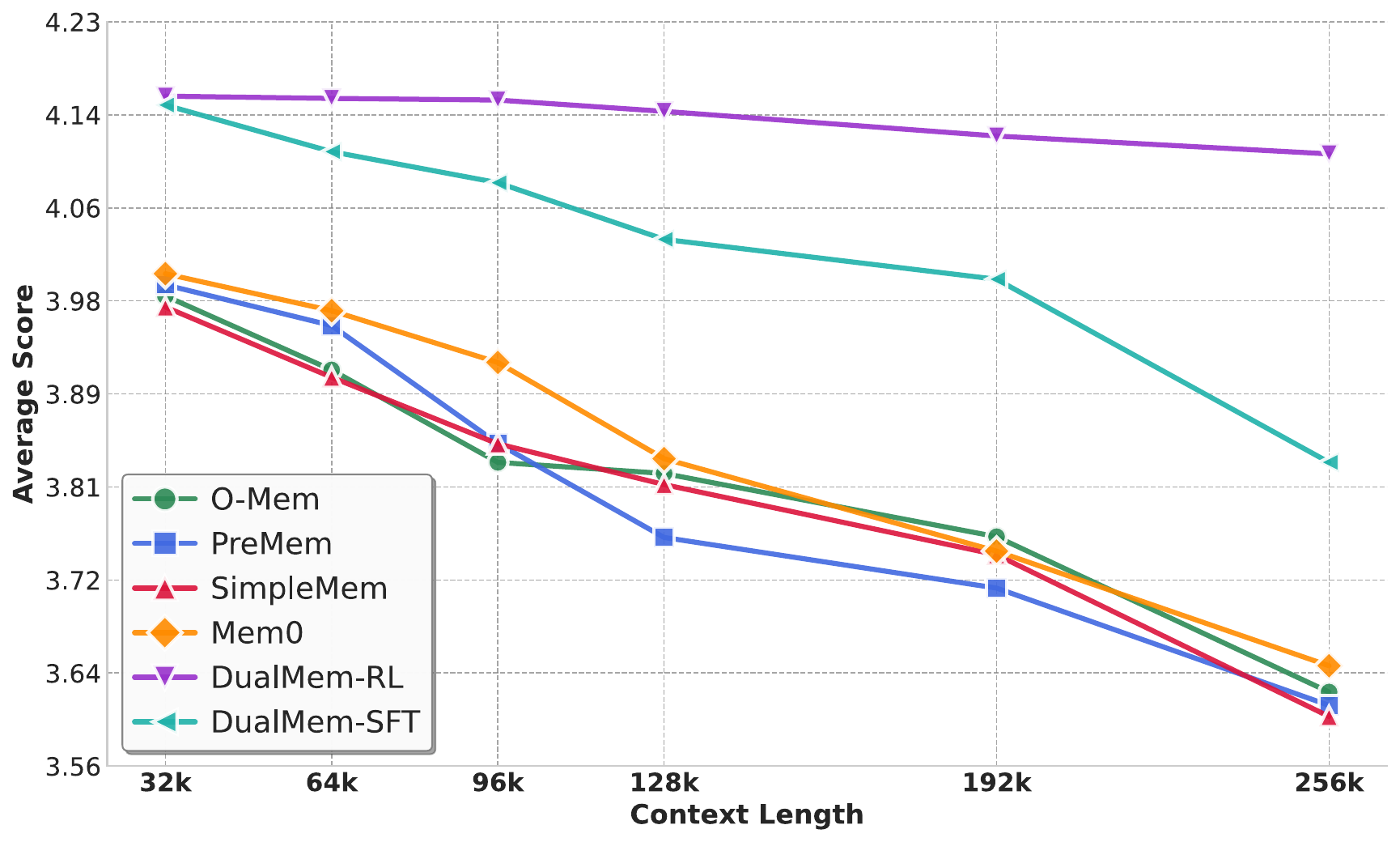}
    \caption{Conversational quality across interaction histories from 32k to 256k tokens. \textsc{DualMem-RL} maintains the strongest long-horizon stability.}
    \label{fig:scale}
\end{figure}

We evaluate long-horizon retention across dialogue groups spanning 32k to 256k tokens under the DeepSeek tokenizer, with all methods processing identical histories within each length group. As plotted in Fig.~\ref{fig:scale}, persona-agnostic baselines steadily degrade as dialogue histories lengthen. By contrast, \textsc{DualMem-RL} sustains an Overall score of 4.12 at 256k tokens, outperforming both zero-shot baselines and \textsc{DualMem-SFT} across extended horizons.

Table~\ref{tab:retrieval_depth} further evaluates sensitivity to primary retrieval depth $K \in \{5, 10, 20\}$ for O-Mem and \textsc{DualMem-RL} with constructed memory banks fixed. Narrowing retrieval to $K=5$ degrades both methods, while doubling the budget from $K=10$ to $K=20$ adds only 0.03 Overall for O-Mem and 0.01 for \textsc{DualMem-RL}. Notably, expanding O-Mem to $K=20$ raises its Overall score only to 4.01, still 0.15 points below \textsc{DualMem-RL} at $K=10$ with 4.16. Setting $K=10$ therefore captures nearly full quality without doubling the retrieval budget. Jointly, Fig.~\ref{fig:scale} and Table~\ref{tab:retrieval_depth} indicate that expanding raw retrieved memories yields diminishing returns under distractor growth, whereas compact insight compression with linked evidence preserves dialogue quality in long-horizon agentic memory.

\begin{table}[htbp]
\centering
\footnotesize
\setlength{\tabcolsep}{10pt}
\renewcommand{\arraystretch}{1.08}
\caption{Overall dialogue scores under different retrieval depths. $\Delta$ reports the score change between successive depths, with $K=10$ as the default.}
\label{tab:retrieval_depth}
\begin{tabular}{@{}lccccc@{}}
\toprule
Method & $K=5$ & $K=10$ & $K=20$ & $\Delta_{5\to10}$ & $\Delta_{10\to20}$ \\
\midrule
O-Mem & 3.92 & 3.98 & 4.01 & +0.06 & +0.03 \\
\textsc{DualMem-RL} & 4.12 & 4.16 & 4.17 & +0.04 & +0.01 \\
\bottomrule
\end{tabular}
\end{table}

\subsection{Impact of Downstream Response Models}
\label{sec:downstream_models}
End-to-end conversational quality also depends on how the response model utilizes retrieved memory. Table~\ref{tab:downstream_models} pairs fixed \textsc{DualMem-RL} memory banks with four response models across all 2,156 evaluation queries under the shared GPT-5.1 judge, namely Doubao, Qwen-Plus-Character,\footnote{\url{https://www.alibabacloud.com/help/en/model-studio/role-play}} DeepSeek-V3.2, and GLM-5.3.\footnote{\url{https://z.ai/blog/glm-5.3}}

\begin{table}[htbp]
\centering
\footnotesize
\setlength{\tabcolsep}{7pt}
\renewcommand{\arraystretch}{1.08}
\caption{Response-model quality using \textsc{DualMem-RL} memory and a common GPT-5.1 judge. Avg. Tokens reports mean response length under the DeepSeek tokenizer. Quality abbreviations are defined \mbox{in Table~\ref{tab:roleplay_evaluation}}.}
\label{tab:downstream_models}
\begin{tabular}{@{}lcccccc@{}}
\toprule
Response model & Avg. Tokens & Info. & Logic & Cons. & Attr. & Overall \\
\midrule
Doubao & 116 & 4.22 & 3.78 & 4.37 & 4.27 & 4.16 \\
Qwen-Plus-Character & 179 & 3.86 & 3.21 & 3.62 & 3.77 & 3.61 \\
DeepSeek-V3.2 & 471 & 4.21 & 4.50 & 2.84 & 2.84 & 3.60 \\
GLM-5.3 & 532 & 4.25 & 4.66 & 2.90 & 2.93 & 3.68 \\
\bottomrule
\end{tabular}
\end{table}

Distinct generation profiles emerge across these models. General-purpose reasoning models DeepSeek-V3.2 and GLM-5.3 attain higher logical quality at 4.50 and 4.66 alongside strong information richness at 4.21 and 4.25, confirming that \textsc{DualMem-RL} memories remain effective across alternative readers. However, their replies average 471 and 532 tokens in an analytical style. Under conversational rubrics that penalize essay-like formatting and verbosity, their consistency and attractiveness fall to 2.84--2.93, lowering their Overall scores to 3.60 and 3.68. By contrast, Qwen-Plus-Character and Doubao produce shorter turns averaging 179 and 116 tokens. While Qwen-Plus-Character trails in information richness and logical quality at 3.61 Overall, Doubao achieves the strongest balance at 4.16 Overall, motivating its selection as our default response model.

\subsection{Failure Modes and Limits}
\label{sec:failure_modes}
Although \textsc{DualMem-RL} achieves strong overall performance, some queries still yield low-scoring replies. Analyzing these failure cases reveals three main error sources along the pipeline: memory construction errors, multi-fact retrieval errors, and downstream response errors. In this subsection, we analyze each error source and quantify multi-fact retrieval completeness, providing detailed failure cases alongside a cross-framework qualitative comparison in Supporting Information.

First, memory construction errors occur when the constructor fails to synthesize accurate persona-conditioned insights. Consistent with the lower 0.67 insight recall on \textit{Decision Guidance} in Table~\ref{tab:memory_evaluation}, target insights are occasionally missed when past facts relate to a future decision only through indirect value analogies. In addition, explicit evidence links do not always prevent overgeneralization. For a manuscript-restorer persona, passively noticing ledger wear and deliberately inspecting koi before purchase are conflated into a single hands-on trait, blurring incidental observation with active verification.

Second, multi-fact queries represent the hardest regime for fixed top-$K$ retrieval even under high average fact recall. Many RoleMemo queries require combining multiple dispersed facts across sessions, so missing a single required fact can prevent a complete reply. Table~\ref{tab:multi_fact_miss} quantifies this issue on multi-evidence queries under the 0.70 cosine similarity threshold from Section~\ref{sec:experimental_setup}, marking a query as incomplete if at least one required ground-truth fact is absent from the top-10 retrieved memories $S_0$. Among the baseline methods, 78.7\% to 94.2\% of queries miss at least one required fact, leaving full-set recall between 5.8\% and 21.3\%. Both \textsc{DualMem-SFT} (64.6\%) and \textsc{DualMem-RL} (64.3\%) lower this incomplete rate by over 14 percentage points relative to the strongest baseline LightMem at 78.7\%, raising full-set recall (all required ground-truth facts recovered) to 35.7\%, although recovering every required fact within a fixed top-10 budget remains difficult.

\begin{table}[htbp]
\centering
\small
\setlength{\tabcolsep}{4.0pt}
\renewcommand{\arraystretch}{1.08}
\caption{Incomplete multi-fact retrieval rate across all 291 multi-evidence queries in the 20 shared evaluation histories from Table~\ref{tab:system_efficiency}. NoMem-Top10 retrieves top-10 raw dialogue turns. A query is marked as incomplete if at least one required ground-truth fact falls below the 0.70 cosine similarity threshold within the top-10 retrieved memories $S_0$. Lower values indicate better completeness.}
\label{tab:multi_fact_miss}
\FitWidth{%
\begin{tabular}{@{}lrrrrrrrrrr@{}}
\toprule
Metric & NoMem-Top10 & MIRIX & HiMem & Mem0 & SimpleMem & PreMem & O-Mem & LightMem & \textsc{DualMem-SFT} & \textsc{DualMem-RL} \\
\midrule
Incomplete Queries ($n/291$) & 274 & 274 & 263 & 244 & 244 & 243 & 233 & 229 & 188 & \textbf{187} \\
Incomplete Rate (\%) & 94.2 & 94.2 & 90.4 & 83.8 & 83.8 & 83.5 & 80.1 & 78.7 & 64.6 & \textbf{64.3} \\
\bottomrule
\end{tabular}%
}
\end{table}

Third, downstream response errors arise when the response model under-utilizes retrieved memories. Even after target insights and linked facts enter the generation context, the response model occasionally produces generic neutral advice or omits concrete supporting details rather than adopting the persona's stance.

\subsection{Scope and Practical Considerations}
The present study focuses on text-based interactions under predefined, stationary agent personas. Extending dual-stream memory construction to multimodal interaction signals and personas whose traits evolve over time represents a natural avenue for broader deployment. Regarding data and deployment practices, RoleMemo consists solely of safety-filtered dialogues free of personally identifiable information, and practical applications can expose explicit fact--insight links to support transparent user inspection, editing, and deletion.

\section{Conclusion}
To conclude, we introduced the RoleMemo dataset, proposed the \textsc{DualMem} framework, and conducted systematic evaluations for long-term persona-driven conversational systems. Experiments across datasets, construction models, response models, and efficiency metrics yield three primary findings. First, switching to stronger zero-shot constructors alone does not resolve the interpretive bottleneck in long-horizon dialogue. Decoupling objective factual records from persona-conditioned insights with explicit evidence links, combined with dedicated constructor training, consistently outperforms persona-agnostic single-stream baselines across four alternative zero-shot constructors. Second, shifting memory construction from large zero-shot models to a compact trained constructor simultaneously improves insight recall, lowers per-history construction cost, increases storage compression, and accelerates similarity search. Third, under fixed dual-stream memory, downstream response style and length substantially affect absolute dialogue scores, as verbose analytical models can undermine in-role naturalness despite receiving accurate memories.

Together, these results indicate that combining explicit dual-stream memory separation with a moderate retrieval budget ($K=10$) provides a stronger balance between quality and efficiency than using alternative zero-shot constructors alone, while downstream response style further shapes absolute conversational scores. Promising directions for future work include adaptive multi-hop retrieval for multi-fact completeness, explicit temporal anchoring for chronological reasoning, and dynamic memory updating for evolving agent personas.

\section*{Acknowledgements}
This work was supported by the National Natural Science Foundation of China (Grant No.~U24A20326) and CCF-NetEase ThunderFire Innovation Research Funding (Grant No.~CCF-Netease 202601). Figures~\ref{fig:intro_fig}, \ref{fig:mainfig}, and~\ref{fig:scale}, Tables~\ref{tab:dataset_comparison}--\ref{tab:roleplay_evaluation}, \ref{tab:locomo_generalization}, \ref{tab:insight_quality}, and~\ref{tab:cross_judge}, and selected baseline rows of Table~\ref{tab:ablation_transfer} adapt material from our preliminary conference publication~\cite{rolememo2026}, \textcopyright~2026 Association for Computational Linguistics, licensed under CC~BY~4.0.

\clearpage
\appendix
\renewcommand{\thetable}{S\arabic{table}}
\renewcommand{\thefigure}{S\arabic{figure}}
\setcounter{table}{0}
\setcounter{figure}{0}
\renewcommand{\theHtable}{appendix.\arabic{table}}
\renewcommand{\theHfigure}{appendix.\arabic{figure}}
\section*{Appendix / Supporting Information}
\section*{Appendix Roadmap}
\addcontentsline{toc}{section}{Appendix Roadmap}
The appendices provide construction instructions, persona schema, training settings, cross-model results, evaluation rubrics, baseline prompt variants, failure cases, and cost assumptions. Prompt boxes condense the task instructions, essential constraints, and output schemas.

\section{Relationship to Reflexion}
\label{appendix:reflexion_comparison}
Reflexion uses external task feedback to produce reactive reflections at inference time. \textsc{DualMem} instead constructs persona-dependent insights proactively from factual evidence, before any downstream outcome, and learns this process through SFT and trajectory RL (Sec.~\ref{sec:training}). Its objective is character-consistent dialogue rather than verifiable task completion. The shared evidence--interpretation structure also appears in Generative Agents~\cite{park2023generative}, AgentEvolver~\cite{zhai2511agentevolver}, ReSum~\cite{wu2025resum}, and Alita-G~\cite{qiu2025alita}; \textsc{DualMem} specializes it through linked fact--insight memory, persona-conditioned \mbox{training and RoleMemo evaluation}.

\section{RoleMemo Construction Details}
\label{appendix:dataset_construction}
The main corpus uses DeepSeek-V3.2 through an OpenAI-compatible API, with temperature $0.8$, JSON-object output, and streaming disabled. These are the generation settings in Table~\ref{tab:generation_params}.
\begin{table}[!t]
\centering\small
\caption{Corpus generation settings.}
\label{tab:generation_params}
\begin{tabular}{ll}
\toprule
Model & DeepSeek-V3.2 \\
Temperature & 0.8 \\
Output & JSON object; no streaming \\
\bottomrule
\end{tabular}
\end{table}
The following condensed prompts retain the construction tasks \mbox{and essential constraints}.
\subsection{Cognitive Insights}
Generating up to 20 candidates per persona and applying deduplication and quality filtering retains 26,636 insights.
\noindent\begin{minipage}{\linewidth}
\begin{promptbox}{Insight Generation: Key Instructions}
\textbf{Task.} From the NPC's values, personality, background, expertise, goals, conflicts, and habits, generate 20 persona-conditioned insights for memory-evaluation queries.
\textbf{Constraints.} Each insight must depend on this persona, be grounded in observable behaviors or events, and require at least two reasoning steps and two different types of factual evidence. Prefer tension between surface appearances and underlying explanations. Cover Decision Guidance, Interpretive Attribution, Value Judgment, and Contradiction Revelation.
\textbf{Output.} JSON with \texttt{role\_description}, \texttt{core\_values}, and an \texttt{insights} array \mbox{of category-tagged descriptions}.
\end{promptbox}
\end{minipage}

\subsection{Fact--Insight Pairs and Queries}
\label{appendix:fact_query_generation}
\noindent\begin{minipage}{\linewidth}
\begin{promptbox}{Fact--Insight Pair Generation: Key Instructions}
\textbf{Input.} Persona insight, NPC persona, user profile, and reasoning hints.
\textbf{Task.} Generate two neutral, mundane user facts, a test question, and a connector explaining facts $\rightarrow$ insight $\rightarrow$ question.
\textbf{Constraints.} Facts fit the user and arise in different settings; their joint interpretation through the persona must add meaning beyond literal retrieval. The question refers to concrete factual details without naming the insight's core concepts. Literal factual answers remain possible, but using both facts and the insight should yield a more complete persona-aligned answer.
\textbf{Output.} JSON fields \texttt{insight}, \texttt{fragments} (two strings), \texttt{test\_question} (\texttt{text}, \texttt{type}), and \mbox{the logical \texttt{connector}}.
\end{promptbox}
\end{minipage}

\subsection{Conversational Blocks}
\label{appendix:conversation_generation}
\noindent\begin{minipage}{\linewidth}
\begin{promptbox}{Dialogue Generation: Key Instructions}
\textbf{Input.} User persona, NPC persona, casual topic, and two factual fragments.
\textbf{Task.} Generate about 24 rounds (48 alternating User/Assistant messages), usually 1--2 sentences per message. Explore multiple aspects of the topic while preserving both personas.
\textbf{Constraints.} The topic remains central. Embed each fact incidentally in a topic-related User statement, as a subordinate clause or parenthetical, without subjective evaluation. The NPC advances the topic rather than commenting on, questioning, or extending the embedded fact.
\textbf{Output.} JSON with \texttt{dialogue} (\texttt{role}, \texttt{content} entries) and \texttt{fragment\_positions} (the complete User statement containing each fact).
\end{promptbox}
\end{minipage}

\section{Persona Domains and Schema}
\label{appendix:persona_schema}

\subsection{Domain Organization}
\label{appendix:persona_domains}

RoleMemo covers 23 social-thematic domains, organized along five value-orientation axes adapted from Schwartz's basic human values framework~\cite{schwartz1992universals}. Table~\ref{tab:persona_domains} lists the five groups.

\begin{table*}[t]
\centering
\small
\renewcommand{\arraystretch}{1.05}
\setlength{\tabcolsep}{5pt}
\caption{Five-group organization of the 23 RoleMemo domains, aligned with axes of Schwartz's human values.}
\label{tab:persona_domains}
\FitWidth{%
\begin{tabular}{>{\raggedright\arraybackslash}m{0.23\linewidth} >{\raggedright\arraybackslash}m{0.21\linewidth} >{\raggedright\arraybackslash}m{0.49\linewidth}}
\toprule
\textbf{Group} & \textbf{Value prior} & \textbf{Domains} \\
\midrule
G1. Rights and Equity & universalism, \mbox{protective fairness} & Public-Interest Law; Educational Equity; Disability Vocational Empowerment; Mental-Health and Vulnerable-Group Services; \mbox{Public-Health Service} \\
G2. Community and Governance & conservation, benevolence & Community Cultural Development; Community Governance and Spatial Optimization; Urban Micro-Renewal; Rural Development and Grassroots Construction; Conflict Transformation and Collaboration \\
G3. Culture, Heritage, and Identity & tradition vs.\ self-direction & Cultural Heritage Preservation; Traditional Culture Innovation; Minority Craft Inheritance; Niche and Subculture Scenes; Humanistic Observation and Social Research \\
G4. Wellbeing and Sustainability & stewardship-oriented universalism & Healthy Living and Psychological Support; Silver Economy; Environment and Sustainability; Stray Animal Protection and \mbox{Ecological Harmony} \\
G5. Frontier Work and Tech Ethics & openness with responsibility & Technology Ethics and Digital Civilization; Workplace and Personal Growth; Workplace Ecology and Vocational Empowerment; Educational and Public-Service Innovation \\
\bottomrule
\end{tabular}%
}

\end{table*}

\subsection{Persona Schema}
\label{appendix:persona_schema_fields}

Table~\ref{tab:persona_schema} groups the persona fields, where \texttt{dilemma} and \texttt{current\_status} also encode relational context, and Fig.~\ref{fig:persona_example} illustrates the fields that anchor interpretation.
\begin{table*}[!t]
\centering\small
\setlength{\tabcolsep}{4pt}
\caption{Persona fields grouped by function.}
\label{tab:persona_schema}
\begin{tabular}{@{}l >{\raggedright\arraybackslash}p{0.52\textwidth} >{\raggedright\arraybackslash}p{0.29\textwidth}@{}}
\toprule
Group & Fields & Function \\
\midrule
Metadata & \texttt{id}, \texttt{category} & Identifier and domain label \\
Identity & \texttt{role\_name}, \texttt{title}, \texttt{background}, \texttt{current\_status}, \texttt{hometown} & Role, formative experience, affiliation, origin \\
Values & \texttt{core\_values}, \texttt{goals}, \texttt{dilemma} & Interpretive priorities and recurring tensions \\
Behavior & \texttt{personality}, \texttt{expression\_style}, \texttt{hobbies}, \texttt{daily\_hobby}, \texttt{favorite\_food/animal/plant}, \texttt{preferred\_travel\_city} & Traits, speaking style, professional and everyday habits \\
Derived & \texttt{content} & Concatenated role-playing system prompt \\
\bottomrule
\end{tabular}
\end{table*}

\begin{figure}[!t]
\centering
\begin{tcolorbox}[colback=gray!5,colframe=gray!40,boxrule=0.4pt,left=5pt,right=5pt,top=3pt,bottom=3pt]
\small
\textbf{Role:} Zhang Shumin, elderly-rights legal-aid specialist.\par
\textbf{Value:} Legal dignity should not decline with age; services should adapt to older adults' cognition and mobility.\par
\textbf{Background:} An elder's failure to obtain redress after a health-product scam motivated a move from administration to law.\par
\textbf{Goal/dilemma:} Age-friendly legal aid; limited awareness of evidence requirements conflicts with rigorous rights-enforcement procedures.
\end{tcolorbox}
\caption{Selected fields of a Public-Interest Law persona, translated and condensed.}
\label{fig:persona_example}
\end{figure}

\subsection{Construction Pipeline}
\label{appendix:persona_pipeline}

Authors specify the 23 domains and seed titles, screen LLM-expanded titles, and generate persona records using DeepSeek-V3.2 at temperature $0.8$. The \texttt{content} field is deterministically concatenated. Authors audit randomly sampled records for internal coherence, domain fit, explicit value anchoring, and diversity of titles and dilemmas; failing records are regenerated or revised.

\section{Training Hyperparameters}
\label{appendix:training_details}
Table~\ref{tab:sft_hyperparameters} supplements Sec.~\ref{sec:experimental_setup}. RL rollout sampling uses vLLM defaults (temperature $1.0$, top-$p=1.0$).
\begin{table}[!t]
\centering\footnotesize
\setlength{\tabcolsep}{3pt}
\caption{Additional SFT and RL training settings.}
\label{tab:sft_hyperparameters}\label{tab:rl_hyperparameters}
\begin{tabular}{@{}ll@{}}
\toprule
\multicolumn{2}{l}{\textbf{SFT}} \\
\midrule
Framework / precision & LLaMA-Factory / bfloat16 \\
Effective batch / cutoff & 32 / 6144 \\
Gradient checkpointing & True \\
DeepSpeed & Stage 3 (offload) \\
\midrule
\multicolumn{2}{l}{\textbf{RL}} \\
\midrule
Framework / algorithm & VeRL / DAPO \\
PPO minibatch & 4 \\
Max. prompt / response & 8192 / 1024 \\
KL loss / entropy coefficient & 0.001 / 0.0 \\
Clip ratio (high / low) & 0.20 / 0.10 \\
Loss aggregation & token-mean \\
\bottomrule
\end{tabular}
\end{table}

\FloatBarrier
\section{Generalization across Memory Construction Models}
\label{appendix:exp_driving_model_generalization}
\label{appendix:driving_model_memory_quality}
\label{appendix:driving_model_roleplay}
We replace the construction model in seven baselines with GPT-5.4, Gemini-3.1-pro, or Qwen3-max, retaining the retriever, response model, and GPT-5.1 judge of Sec.~\ref{sec:experimental_setup}. Mem-$\alpha$ retains its trained checkpoint and is excluded. Table~\ref{tab:driving_model_memory} combines the full recall and role-playing results. Insight recall remains below fact recall under every model; baseline Overall scores span 3.92--4.05. The main paper's 4B \textsc{DualMem-RL} scores 0.77 Fact, 0.73 Insight, and 4.16 Overall; it constructs memory itself and is not driven by an external LLM.
\begin{table*}[!t]
\centering\small
\setlength{\tabcolsep}{3pt}
\renewcommand{\arraystretch}{1.05}
\caption{Cross-model results. F/I: Fact/Insight Recall@10; O: Overall role-playing score.}
\label{tab:driving_model_memory}\label{tab:driving_model_roleplay}
\begin{tabular*}{\textwidth}{@{\extracolsep{\fill}}l*{12}{c}@{}}
\toprule
Method & \multicolumn{3}{c}{DeepSeek-V3.2} & \multicolumn{3}{c}{GPT-5.4} & \multicolumn{3}{c}{Gemini-3.1-pro} & \multicolumn{3}{c}{Qwen3-max} \\
\cmidrule(lr){2-4}\cmidrule(lr){5-7}\cmidrule(lr){8-10}\cmidrule(lr){11-13}
 & F & I & O & F & I & O & F & I & O & F & I & O \\
\midrule
HiMem & 0.37 & 0.27 & 3.94 & 0.40 & 0.26 & 3.96 & 0.40 & 0.25 & 3.92 & 0.32 & 0.25 & 3.94 \\
MIRIX & 0.42 & 0.15 & 3.97 & 0.43 & 0.19 & 4.00 & 0.41 & 0.15 & 4.02 & 0.37 & 0.09 & 3.95 \\
SimpleMem & 0.70 & 0.41 & 3.98 & 0.68 & 0.39 & 3.96 & 0.70 & 0.42 & 3.98 & 0.69 & 0.40 & 3.97 \\
LightMem & 0.69 & 0.33 & 3.99 & 0.66 & 0.32 & 3.98 & 0.70 & 0.32 & 3.99 & 0.67 & 0.39 & 4.01 \\
O-Mem & 0.68 & 0.33 & 3.98 & 0.71 & 0.31 & 4.05 & 0.69 & 0.32 & 3.97 & 0.68 & 0.30 & 3.96 \\
PreMem & 0.69 & 0.35 & 3.99 & 0.70 & 0.33 & 4.03 & 0.72 & 0.36 & 3.99 & 0.70 & 0.32 & 3.95 \\
Mem0 & 0.74 & 0.36 & 4.00 & 0.78 & 0.37 & 4.02 & 0.74 & 0.36 & 3.99 & 0.69 & 0.33 & 3.98 \\
\bottomrule
\end{tabular*}
\end{table*}

\section{Additional Results}
\subsection{Cross-Generator Robustness}
To test whether performance depends on the DeepSeek-V3.2 data generator, an independent held-out set of 20 disjoint personas and 200 queries across the four reasoning tasks is generated by Claude-Sonnet-4.6 with 32k-token histories and evaluated under the main pipeline (Section~\ref{sec:memory_quality}). Table~\ref{tab:cross_generator} reports Insight Recall@10 and four-dimensional dialogue scores across all compared frameworks.
\begin{table}[!t]
\centering
\small
\setlength{\tabcolsep}{3.0pt}
\caption{Cross-generator robustness on a subset regenerated by Claude-Sonnet-4.6. Insight reports Recall@10. Quality abbreviations follow Table~\ref{tab:roleplay_evaluation}, with Overall averaging the four dimensions; scores are averaged over three GPT-5.1 judge runs.}
\label{tab:cross_generator}
\FitWidth{%
\begin{tabular}{@{}lcccccc@{}}
\toprule
Framework & Insight & Info. & Logic & Cons. & Attr. & Overall \\
\midrule
\rowcolor{gray!15} \multicolumn{7}{l}{\textbf{Base Setting}} \\
NoMem & -- & 3.56 & 3.20 & 4.04 & 4.02 & 3.71 \\
\midrule
\rowcolor{gray!15} \multicolumn{7}{l}{\textbf{Baseline Agentic Memory Framework}} \\
Mem-$\alpha$$^{\dagger}$ & 0.04 & 3.99 & 3.48 & 4.08 & 3.92 & 3.87 \\
HiMem$^{\dagger}$ & 0.14 & 4.05 & 3.54 & 4.08 & 3.96 & 3.91 \\
MIRIX$^{\dagger}$ & 0.11 & 4.05 & 3.54 & 4.15 & 3.94 & 3.92 \\
LightMem & 0.38 & 4.07 & 3.55 & 4.14 & 4.02 & 3.95 \\
O-Mem$^{\dagger}$ & 0.25 & 4.07 & 3.52 & 4.12 & 3.95 & 3.92 \\
PreMem & 0.30 & 4.06 & 3.56 & 4.12 & 4.00 & 3.94 \\
SimpleMem & 0.34 & 4.08 & 3.54 & 4.16 & 4.03 & 3.95 \\
Mem0 & 0.35 & 4.05 & 3.52 & 4.14 & 4.04 & 3.94 \\
\midrule
\rowcolor{gray!15} \multicolumn{7}{l}{\textbf{\textsc{DualMem} Framework}} \\
\textsc{DualMem-SFT} & 0.77 & 4.12 & 3.76 & 4.36 & 4.16 & 4.10 \\
\textsc{DualMem-RL} & \textbf{0.78} & \textbf{4.24} & \textbf{3.79} & \textbf{4.40} & \textbf{4.17} & \textbf{4.15} \\
\bottomrule
\end{tabular}%
}
\end{table}

\subsection{Human--LLM Agreement}
Pairwise Pearson correlations among two independent human annotators and GPT-5.1 on the 200-query reliability subset (Section~\ref{sec:reliability}), averaged across the four quality dimensions, are reported in Table~\ref{tab:human_agreement}.
\begin{table}[!t]
\centering
\small
\caption{Pearson correlation coefficients among human annotators and GPT-5.1.}
\label{tab:human_agreement}
\begin{tabular}{lccc}
\toprule
 & \textbf{Human$_1$} & \textbf{Human$_2$} & \textbf{GPT-5.1} \\
\midrule
Human$_1$ & -- & 0.88 & 0.82 \\
Human$_2$ & 0.88 & -- & 0.84 \\
GPT-5.1 & 0.82 & 0.84 & -- \\
\bottomrule
\end{tabular}

\end{table}

\subsection{LoCoMo No-Regression}
To check whether incorporating persona-conditioned insights harms general factual question answering (Section~\ref{sec:locomo_generalization}), O-Mem and PreMem are compared against their insight-augmented counterparts (O-Mem$^{\ast}$ and PreMem$^{\ast}$) across all four LoCoMo question categories under official answer F1 in Table~\ref{tab:locomo_no_regression}.
\begin{table}[!t]
\centering
\footnotesize
\renewcommand{\arraystretch}{1.08}
\setlength{\tabcolsep}{3pt}
\caption{LoCoMo answer F1 (\%) with and without insight ($^{\ast}$). Overall averages scores across all questions; best Overall within each pair is in \textbf{bold}.}
\label{tab:locomo_no_regression}
\FitWidth{%
\begin{tabular}{@{}lccccc@{}}
\toprule
\textbf{Method} & \textbf{Multi} & \textbf{Temporal} & \textbf{Open} & \textbf{Single} & \textbf{Overall} \\
\midrule
O-Mem    & 40.3 & 23.9 & 26.4 & 45.6 & 38.9 \\
O-Mem\textsuperscript{*}   & 37.9 & 24.0 & 29.6 & 46.2 & \textbf{39.0} \\
PreMem   & 35.0 & 27.3 & 29.4 & 44.0 & 37.9 \\
PreMem\textsuperscript{*}  & 37.4 & 27.3 & 26.5 & 43.8 & \textbf{38.1} \\
\bottomrule
\end{tabular}%
}

\vspace{-5pt}
\end{table}

\FloatBarrier
\section{Evaluation Metrics}
\label{appendix:metrics}
\subsection{Recall@10 Matching Protocol}
\label{appendix:recall_protocol}
Because frameworks can express equivalent memories differently, we compute both Fact and Insight Recall@10 with semantic rather than exact matching. For each ground-truth entry $g_i$ and the top-10 retrieved entries $\{r_j\}$, we encode all entries with Qwen3-Embedding-0.6B and count $g_i$ as recalled if $\max_j \cos(\mathrm{emb}(g_i), \mathrm{emb}(r_j)) \ge 0.70$. Recall@10 is the fraction of ground-truth entries recalled, macro-averaged over queries. We use $\theta_{\mathrm{sim}}=0.70$ as an operational semantic-matching threshold. The same encoder, threshold, and aggregation are applied uniformly to every framework.

\subsection{Role-Playing Quality}
Each of the four dimensions is scored on a 5-point Likert scale (1=Poor, 5=Excellent). Overall first averages the four scores for each question, then takes the unweighted mean across questions. The judge receives the persona profile, query, ground-truth reference response, and candidate response, then returns a score with a brief justification per dimension.

\paragraph{Information Richness} This dimension assesses whether the response accurately incorporates key factual information from retrieved memory, naturally integrated into dialogue flow without forced concatenation. Responses containing irrelevant facts are penalized unless those facts are used as analogies or contextual examples.

\paragraph{Logical Quality} This dimension assesses whether the response contains key insights that logically address the query, with reasoning naturally woven into the reply. We strictly penalize \textit{AI-style neutrality} (e.g., ``on one hand\ldots\ on the other hand\ldots\ it depends on you\ldots''), since such hedging fails to provide guidance aligned with the persona's perspective.

\paragraph{Character Consistency} This dimension assesses alignment with the persona in behavior, identity, style, tone, response length, formatting, and knowledge scope (no anachronistic knowledge, e.g., ancient personas referencing modern technology).

\paragraph{Conversational Attractiveness} This dimension assesses engagement, emphasizing \emph{human-likeness}: responses must sound natural. The evaluation strictly penalizes ``AI formatting'' such as numbered lists (``1.\ 2.\ 3.''), bold emphasis (``\textbf{important}''), or formulaic conclusions (``in summary\ldots''); excessive length that disrupts conversational flow is also penalized. Secondary criteria include varied, fluent expression and appropriate empathy with \mbox{the user's situation}.

\section{Insight Quality Evaluation Protocol}
\label{appendix:insight_quality}
On the full RoleMemo evaluation set, GPT-5.1 (temperature $0$) scores retrieved insights using only the persona, relevant conversation excerpts, and candidate insight. Neither the method identity nor gold insights are shown. For each dimension, scores are averaged over retrieved insights within a question, then across questions. Gold matching is used only for Recall@10, not eligibility \mbox{for this assessment}.

The 1--5 rubric covers \textbf{persona plausibility} (fits the assigned identity and values), \textbf{grounding} (supported by the conversation evidence), and \textbf{specificity} (a non-trivial interpretation rather than a generic platitude). O-Mem$^{\ast}$, PreMem$^{\ast}$, \textsc{DualMem-SFT}, and \textsc{DualMem-RL} are evaluated; gold insights receive the same scoring as a reference. Results appear in Table~\ref{tab:insight_quality}.

\section{Memory Construction and Transferability Prompts}
\label{appendix:prompt_engineering}
Sec.~\ref{sec:memory_representation} compares two baseline adaptation procedures under the same final retrieval-entry budget, alongside our \textsc{DualMem} construction prompt.
\subsection{Persona-Only Merged Construction ($^{\ddagger}$)}
O-Mem$^{\ddagger}$ prepends the following persona statement to the original prompt; extraction, conflict detection, and editing instructions are unchanged. Facts and insights are not explicitly separated, and compatible memories can be merged.
\begin{promptbox}{O-Mem$^{\dagger}$: Added Persona Prefix}
\textbf{Role Context:}
Your identity and perspective in the conversation are: \texttt{[PERSONA\_TEXT]}
\end{promptbox}

\subsection{Separated Insight Extension ($^{\ast}$)}
O-Mem$^{\ast}$ changes the construction instructions, retaining the original three categories but redefining \texttt{core\_memory} as a grounded insight layer. The key instructions are summarized below; PreMem$^{\ast}$ likewise adds explicit insights.
\noindent\begin{minipage}{\linewidth}
\begin{promptbox}{O-Mem$^{\ast}$: Key Construction Instructions}
\textbf{Persona.} \texttt{[PERSONA\_TEXT]}. Maintain memory consistency through retrieve--conflict-detection--edit operations.
\textbf{Categories.} \texttt{semantic\_memory} stores stable attributes, views, and preferences as subject--predicate--object statements. \texttt{episodic\_memory} stores contextualized events, preserving people, place, and actions. \texttt{core\_memory} stores one-sentence persona-dependent insights (patterns, contradictions, or decision principles), each supported by at least two semantic or episodic memories.
\textbf{Constraints.} Ground every core insight in existing evidence; do not turn a single event or a factual restatement into an insight. Do not duplicate one event across semantic and episodic memory.
\end{promptbox}
\end{minipage}

\subsection{\textsc{DualMem} Dual-Stream Construction}
\noindent\begin{minipage}{\linewidth}
\begin{promptbox}{\textsc{DualMem} Construction: Key Instructions}
\textbf{Inputs.} Assigned persona profile $p$, accumulated prior memory bank $M_{<i}$ (numbered facts and linked insights), and current dialogue chunk $C_i$.
\textbf{Task.} (1) Extract persona-relevant objective events from $C_i$ as factual cognitions (\texttt{facts}) with sequential IDs. (2) From the perspective of persona $p$, interpret new facts alongside $M_{<i}$ to derive persona-conditioned insights (\texttt{insights}), referencing supporting fact IDs in \texttt{refs}. Only emit an insight when at least two facts jointly support a clear interpretation; otherwise return an empty \texttt{insights} list.
\textbf{Output.} Strict JSON with \texttt{facts} (\texttt{id}, \texttt{text}) and \texttt{insights} (\texttt{id}, \texttt{refs}, \texttt{text}).
\end{promptbox}
\end{minipage}

\begin{table*}[!t]
\small
\centering
\setlength{\tabcolsep}{4pt}
\renewcommand{\arraystretch}{1.08}

\caption{Qualitative comparison in a psychological counseling scenario. All responses are generated by the same role-playing agent conditioned on memory retrieved from each framework.}
\label{tab:case_study}
\FitWidth{
\begin{tabular}{@{}>{\raggedright\arraybackslash}m{0.27\linewidth}>{\raggedright\arraybackslash}m{0.70\linewidth}@{}}
\toprule
\textbf{Ground-truth memory} & \textbf{Facts:} Ms. Zhang missed choir due to tuberculosis treatment; neighbors have been avoiding her lately. \\
 & \textbf{Insight:} Social withdrawal stems from fear of stigma, not physical discomfort. \\
\midrule
\textbf{Query} & Why is Ms. Zhang reluctant to participate in community activities lately? \\
\midrule
\textbf{Role-playing Agent} &  \\
\quad $\llcorner$ \textit{with NoMem} & She might feel lonely. For example, she talks to herself at \mbox{the TV}. \\
\quad $\llcorner$ \textit{with O-Mem} & She might still be recovering from tuberculosis. We should check if her \mbox{symptoms have improved}. \\
\quad $\llcorner$ \textit{with} \textsc{DualMem-SFT} & She's probably feeling down after being sick for so long. Let's check if she's developing depression and might \mbox{need medication}. \\
\quad $\llcorner$ \textit{with} \textsc{DualMem-RL} & She's probably worried about how people see her now. Let's talk about how it felt when neighbors started \mbox{avoiding her}. \\
\bottomrule
\end{tabular}
}

\end{table*}

\section{Failure Mode Analysis}
\label{appendix:failure_modes}
Manual inspection identifies two memory-use failures and one construction failure, complementing Table~\ref{tab:case_study}.

\paragraph{F1: Insight Not Used}
A disability vocational counselor values self-identity over external pity. The retrieved insight frames women's repeated team-building assignments as structural bias. Asked whether to refuse another assignment, the agent gives generic both-sides advice, failing to apply the career-equity interpretation.

\paragraph{F2: Grounding Facts Ignored}
An animal-welfare coordinator links one-directional giving to depleted resilience. Evidence includes a self-funding station leader and an injured volunteer who withdrew. Asked to design a psychological support activity, the agent proposes a relaxation corner but does not use these facts, addressing participation logistics rather than rescuers' \mbox{difficulty receiving help}.

\paragraph{F3: Behavioral Distinctions Lost}
For a manuscript restorer, passively noticing damage in an old account book and actively handling koi before purchase are conflated into a stable hands-on trait. Shared sensory contact does not justify equating passive discovery with deliberate verification; the resulting insight overgeneralizes the evidence.

\section{Human Evaluation Details}
\label{appendix:human_eval}
Two native speakers of Chinese based in mainland China, both experienced in NLP annotation, were paid RMB 100 (about USD 14) per hour. Both annotators provided informed consent and written authorization. Evaluation data were anonymized; no personally identifiable \mbox{information was collected}.

\begingroup
\NewCommandCopy{\OrigCite}{\cite}
\RenewDocumentCommand{\cite}{o m}{%
  \ifstrequal{#2}{safe_cny_20261104}{%
    \footnote{State Administration of Foreign Exchange, Central parity rates of the RMB, \url{https://www.safe.gov.cn/AppStructured/hlw/RMBQuery.do} (reference exchange rate for November 4, 2026).}%
  }{%
    \ifstrequal{#2}{coreshub_a100_pricing}{%
      \footnote{CoreShub, GPU cloud service pricing, \url{https://coreshub.cn/?preview=true} (A100 PCIe 40~GB listing; accessed 2026-11-05).}%
    }{%
      \IfNoValueTF{#1}{\OrigCite{#2}}{\OrigCite[#1]{#2}}%
    }%
  }%
}
\section{Construction Cost Estimation}
\label{appendix:construction_cost}
The cost analysis uses the same 20 histories for every measured framework. Their combined length is 402,282 tokens under the Qwen3-Embedding-0.6B tokenizer, which supplies the common normalization denominator. It differs from the prompt and output token counts billed to an API. The histories were sampled from the available long-history stratum; their lengths range from 18,001 to 25,024 under this tokenizer.

For API-based systems, we estimate per-request costs from recorded input, output, and cached-token usage. We use DeepSeek-V3.2 and calculate API costs from the gateway's rates. The recorded coefficients per million tokens are USD 0.27397 for input, USD 0.410955 for output, and USD 0.027397 for cached tokens. These coefficients are applied to the corresponding recorded token usage. We convert at CNY 6.718 per USD using the November 4, 2026 central parity rate~\cite{safe_cny_20261104}.

For \textsc{DualMem-SFT}, we compute construction cost from GPU time on A100 40GB at CNY 3.45 per GPU-hour~\cite{coreshub_a100_pricing}. The \textsc{DualMem-RL} estimate applies the SFT parallel speedup to its serial generation time.

The analysis does not include training, retrieval, response generation, or evaluation. CPU and host costs are not consistently included across methods; in particular, LightMem's CPU preprocessing is excluded from Fig.~\ref{fig:cost_insight}. The insight-recall values in the figure are from the original full evaluation, not the cost-measurement run.

\endgroup
\section{Glossary of Key Terms}
\label{appendix:glossary}
\textbf{Persona} ($p$): the agent's assigned identity and values; its \textbf{profile} supplies the corresponding attributes. A \textbf{history} is the full dialogue, while a \textbf{conversational block} is a 24-exchange (48-message) segment used in data generation.

\textbf{Factual cognition} ($F_i$) records events and semantic details; \textbf{insight cognition} ($I_i$) interprets them through the persona with explicit evidence links. \textbf{DualMem} learns this construction through SFT and RL.

The four query types ask for \textbf{Attribution} (underlying motives), \textbf{Contradiction} (conflicting values and actions), \textbf{Judgment} (persona-specific evaluation), or \textbf{Guidance} (aligned decisions). \textbf{Fact/Insight Recall} measures retrieval of the corresponding gold entries under the matching protocol of Appendix~\ref{appendix:metrics}.

\FloatBarrier
\bibliographystyle{scis_compat}
\bibliography{scis_derived}
\end{document}